%% file: preprint.tex
\documentclass[10pt]{article}

\usepackage[letterpaper,margin=1in]{geometry}
\usepackage[T1]{fontenc}
\usepackage{lmodern}            % Latin Modern body + math, as in MIRA
\IfFileExists{tgheros.sty}{\newcommand{\headfont}{\fontfamily{qhv}\selectfont}}
                          {\newcommand{\headfont}{\fontfamily{phv}\selectfont}}
\usepackage{microtype}

\usepackage{xspace}
\usepackage[dvipsnames]{xcolor}
\usepackage{graphicx}
\usepackage{amsmath,amssymb}
\usepackage{booktabs}
\usepackage[numbers,sort&compress]{natbib}
\usepackage[format=plain,labelformat=simple,labelsep=quad,font=small,labelfont=bf,singlelinecheck=false,compatibility=false]{caption}
\usepackage[font=footnotesize,skip=3pt,subrefformat=parens]{subcaption}
\usepackage[hyphens]{url}
\usepackage{pifont}
\usepackage{enumitem}
\usepackage{titlesec}
\usepackage{fancyhdr}
\usepackage[most]{tcolorbox}
\usepackage{placeins}   % \FloatBarrier, keeps appendix floats in their section

\input{preamble}

\makeatletter
\providecommand\@LN[2]{}
\providecommand\@LN@col[1]{}
\makeatother

\newcommand{\hidisr}{HiDi\,+\,self-rollout\xspace}

\definecolor{accent}{rgb}{0.16,0.38,0.62}
\definecolor{hidired}{RGB}{184,49,47}   % same red as HiDi in the plots
\usepackage[pagebackref,breaklinks,colorlinks,allcolors=accent]{hyperref}
\usepackage[capitalize]{cleveref}
\crefname{section}{Sec.}{Secs.}
\Crefname{section}{Section}{Sections}
\crefname{table}{Tab.}{Tabs.}
\crefname{figure}{Fig.}{Figs.}
\crefname{equation}{Eq.}{Eqs.}

\titleformat{\section}{\headfont\Large\bfseries}{\thesection}{1em}{}
\titleformat{\subsection}{\headfont\large\bfseries}{\thesubsection}{1em}{}
\titleformat{\subsubsection}{\headfont\normalsize\bfseries}{\thesubsubsection}{1em}{}
\titlespacing*{\section}{0pt}{2.2ex plus .5ex}{1.0ex}
\titlespacing*{\subsection}{0pt}{1.6ex plus .4ex}{0.6ex}

\makeatletter
\renewcommand\paragraph{\@startsection{paragraph}{4}{\z@}%
  {0.8ex \@plus 0.2ex \@minus 0.1ex}{-1em}{\normalfont\normalsize\bfseries}}
\makeatother

\fancypagestyle{plain}{\fancyhf{}\fancyfoot[C]{\small\thepage}}

\renewenvironment{abstract}{%
  \par\noindent\begin{minipage}{\linewidth}\small\setlength{\parindent}{0pt}}%
  {\end{minipage}\par}

\newcounter{savedpage}
\newcommand{\maketitlesupplementary}{\setcounter{page}{\value{savedpage}}%
  \begin{center}{\Large\bfseries Appendix}\end{center}\vspace{0.5em}%
  \suppressfloats[t]}   % no figure above the "Appendix" title on its first page

\newcommand{\projecturl}{https://mirlanium.com/hidi}   % TODO
\hypersetup{pdftitle={HiDi: Long-Horizon World Model Pretraining in High-Dimensional Semantic Space},
            pdfauthor={Mirlan Karimov et al.}}

\makeatletter
\let\hidi@origincludegraphics\includegraphics
\renewcommand{\includegraphics}[2][]{%
  \ifcsname hidi@w@#2\endcsname
    \hidi@origincludegraphics[width=\csname hidi@w@#2\endcsname]{#2}%
  \else
    \hidi@origincludegraphics[#1]{#2}%
  \fi}
\newcommand{\setfigwidth}[2]{\expandafter\def\csname hidi@w@#1\endcsname{#2}}
\let\hidi@origresizebox\resizebox
\renewcommand{\resizebox}[3]{%
  \def\hidi@arg{#2}\def\hidi@bang{!}%
  \ifx\hidi@arg\hidi@bang\adjustbox{max width=#1}{#3}\else\hidi@origresizebox{#1}{#2}{#3}\fi}
\makeatother

\setfigwidth{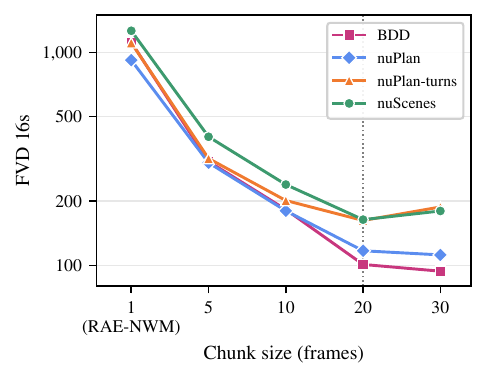}{0.5\textwidth}  % Fig. 5
\setfigwidth{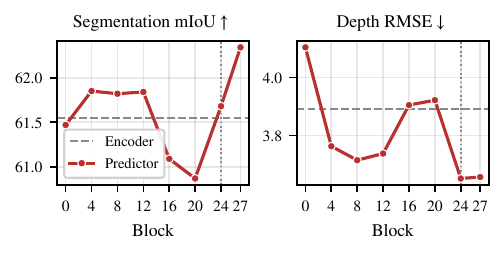}{0.5\textwidth}                  % Fig. S2
\setfigwidth{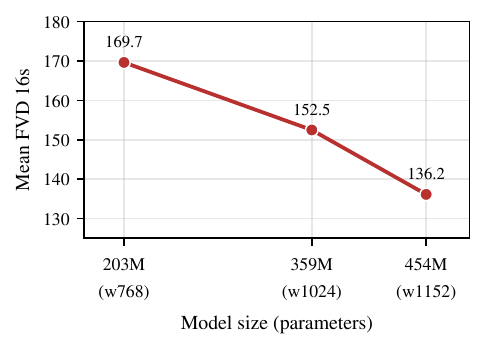}{0.5\textwidth}                 % Fig. S3

\begin{document}

% ================================================================= title block
\thispagestyle{plain}
\begin{tcolorbox}[enhanced,colback=hidired!2,colframe=hidired!2,arc=6pt,
                  left=14pt,right=14pt,top=12pt,bottom=12pt,boxrule=0pt]
  {\headfont\fontsize{26}{30}\selectfont\bfseries\color{hidired}HiDi}\par\vspace{4pt}
  {\headfont\Large\bfseries\raggedright\hyphenpenalty=10000 Long-Horizon World Model Pretraining in High-Dimensional Semantic Space}\par
  \vspace{12pt}
  Mirlan Karimov\textsuperscript{1,3}, Boyang Zheng\textsuperscript{2},
  Julian Wiederer\textsuperscript{3}, Marc Pollefeys\textsuperscript{1,4}\par\vspace{6pt}
  {\small\textbf{\textsuperscript{1}ETH Zurich\quad
  \textsuperscript{2}New York University\quad
  \textsuperscript{3}Mercedes-Benz AG\quad
  \textsuperscript{4}Microsoft}}\par
  \vspace{12pt}
  {\leftskip=1.5em\rightskip=1.5em\input{sec/0_abstract}\par}
  \vspace{10pt}
  {\small
  \textbf{Project page:} \href{\projecturl}{\texttt{\projecturl}}}
\end{tcolorbox}
\vspace{4pt}

\begin{figure}[h]
  \centering
  \includegraphics[width=\textwidth]{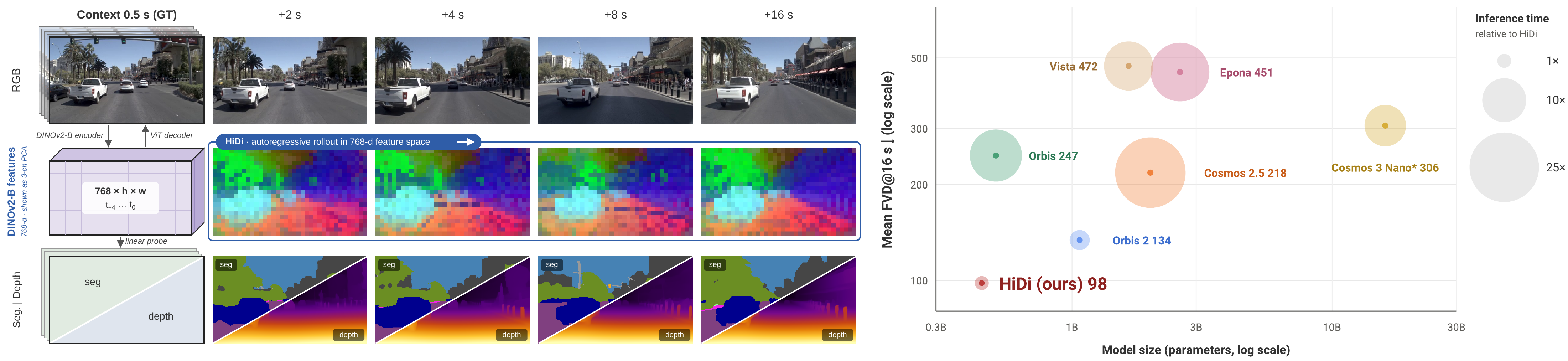}
  \caption{\textbf{Left:} Given five ground-truth context frames,
    HiDi predicts the future directly in uncompressed DINOv2-B feature space
    (middle; PCA only for visualization). From the same predicted features, the
    RAE (ViT) decoder renders RGB (top) and lightweight linear heads read out
    segmentation and depth from predicted latents (bottom; probe training in the appendix).
    \textbf{Right:} FVD at 16\,s, averaged over BDD, nuPlan, nuPlan-turns and
    nuScenes, versus model size; bubble size is inference time relative to
    HiDi. HiDi is the smallest, fastest and best-scoring model. All baselines
    evaluated under an identical protocol.}
  \label{fig:teaser}
\end{figure}

% ================================================================= body
\input{sec/1_intro}

\input{sec/3_related_work}

\input{sec/2_methodology}
\input{sec/4_experiments}
\input{sec/6_conclusion}

% \section*{Acknowledgments}  % TODO: compute (JSC Jupiter), nxtAIM / funding, collaborators

{\small
\bibliographystyle{ieeenat_fullname}
\bibliography{main}}

% ================================================================= appendix
\clearpage
\appendix
\setcounter{savedpage}{\value{page}}
% In the appendix, flush pending floats before every new section so figures and
% tables stay with the section that references them instead of piling up at the end.
\let\origsection\section
\renewcommand{\section}{\FloatBarrier\origsection}
\input{sec/X_suppl}

\end{document}

%% file: preamble.tex
\usepackage{booktabs}
\usepackage{float}
\usepackage{needspace}
\usepackage{adjustbox}   % max width: shrinks only if too wide, never enlarges
\newcommand{\stk}[2][c]{\begin{tabular}[c]{@{}#1@{}}#2\end{tabular}}  % stacked cell; \stk[l]{..} for left-aligned

%% file: sec/0_abstract.tex
\begin{abstract}
Driving world models typically operate in highly compressed latent spaces
learned with a reconstruction objective, trading away semantic structure for
compactness. The high-dimensional features of frozen foundation encoders
carry strong semantics, and representation autoencoders have shown that they
can be generated directly for images. However, they are widely believed to be
unsuited to long-horizon autoregressive generation, as rollouts degrade rapidly. In this work, we challenge this belief. We introduce \textbf{HiDi}, the
first world model to generate long-horizon driving video autoregressively in
the uncompressed 768-dimensional feature space of a frozen
DINOv2\nobreakdash-B encoder, with a single flow matching transformer and no
feature compression. High dimensionality does not preclude long-horizon generation:
short-chunk rollouts deteriorate in both 768- and 16-dimensional spaces. Predicting chunks of frames jointly lowers
FVD at 16\,s about eightfold over single-frame targets, and self-rollout
fine-tuning reduces the remaining exposure bias. On four driving evaluation
sets, HiDi is on par with the strongest prior model, Orbis~2, and surpasses
it after self-rollout fine-tuning with a single predictor, $2.4\times$ fewer
parameters, about 40\% less training data, and $2.1\times$ faster generation.
Its internal features retain the semantics of the encoder, reaching 61.6 mIoU
on Cityscapes and 3.67 RMSE on KITTI depth, outperforming Orbis~2. Code and model
weights will be released.
\end{abstract}

%% file: sec/1_intro.tex
\section{Introduction}
\label{sec:intro}

Driving world models serve as simulators that generate realistic futures for testing driving policies, and as backbones whose representations support downstream perception and planning. Most progress so far has targeted the first. State-of-the-art models~\cite{gaia1,genad,vista,epona,cosmos25,orbis} generate video in the latent space of an autoencoder trained for reconstruction, which carries little semantic structure, so high visual quality does not come with strong representations that downstream tasks rely on.

This design follows from two widely held beliefs that features of semantic encoders cannot be decoded faithfully to pixels, and that diffusion models struggle in high-dimensional latent spaces. Together with the trade-off between reconstruction and generation in learned autoencoders~\cite{vavae,dieleman2025latents}, the two assumptions have led to compact latents, with semantics added by aligning them to foundation features~\cite{repa,vavae}. In driving, Orbis~2~\cite{orbis2} follows the same logic: it compresses
DINOv2 features to 16 dimensions for a high-level predictor that carries
semantics and delegates pixel generation to a second predictor with its
own tokenizer. 

Representation autoencoders~\cite{rae,raev2} recently challenged both beliefs
for images, showing that frozen DINOv2 features can be decoded with high
fidelity and modeled directly by diffusion transformers. Whether this carries
over to long-horizon autoregressive video of dynamic, multi-agent scenes such
as driving remains open. So far, research has shown that it does not, since models that generate video from
foundation features compress them first~\cite{videorae,vrae,mira,orbis2}, and
the one that keeps them uncompressed, RAE-NWM~\cite{raenwm}, predicts single
frames at low resolution and frame rate. Orbis~2 reports that rollouts in the
full space degrade quickly and attributes this to its
dimensionality~\cite{orbis2}; we observe the same failure on driving data
with the single-frame target of RAE-NWM and with next-frame prediction.

We show that this failure is not inherent to the feature space. We introduce
\textbf{HiDi}, a flow matching transformer that autoregressively predicts
chunks of frames in the uncompressed feature space of a frozen
DINOv2\nobreakdash-B encoder. To our
knowledge, it is the first model to sustain long-horizon autoregressive
generation in the full feature space of a foundation encoder: 16\,s of
10\,Hz driving video, on par with the strongest compressed-latent model.
HiDi thereby extends representation autoencoders from images to long-horizon
world modeling with no learned compression, no second predictor, and no
encoder training. Since the encoder is frozen, there is no trade-off between
reconstruction and generation to balance. The latent space keeps the
semantics of DINOv2 and decodes with higher fidelity than the compact
tokenizers of prior driving models. What made earlier attempts fail is not
dimensionality but the number of autoregressive steps: every step feeds the
model's errors back as input, and in continuous spaces this compounding can
grow exponentially~\cite{simchowitz}. The same failure appears in a
16-dimensional latent, predicting chunks of frames jointly lowers FVD at
16\,s about eightfold, and fine-tuning on the model's own rollouts slows the
remaining degradation. We study the unconditional pretraining stage, as in
Orbis~2; action conditioning is left to future work.

With pretraining alone, HiDi is on par with Orbis~2 in FVD on four driving evaluation sets, and with self-rollout fine-tuning, it improves on it at 16\,s on
all four. It does so with one predictor instead of two, $2.4\times$ fewer
parameters, about 40\% less training data, no encoder training, a decoder
trained on a fifth of the tokenizer data, and $2.1\times$ faster
generation.
At the same time, linear probes on its internal features reach 61.6 mIoU on
Cityscapes and 3.67 RMSE on KITTI depth, compared with 58.3 and 4.16 for
Orbis~2, with the largest segmentation gains on rare object classes.

\noindent Our contributions are:
\begin{itemize}
    \item We present HiDi, the first world model to generate long-horizon
      driving video autoregressively in uncompressed DINOv2\nobreakdash-B
      space, extending representation autoencoders from images to world
      modeling with a single predictor.
    \item We show that rollout degradation in this space is governed
      primarily by the number of autoregressive steps, not by
      dimensionality: it appears in a 16-dimensional latent as well.
      Chunked prediction reduces the number of steps, and self-rollout
      fine-tuning reduces exposure bias.
    \item HiDi matches Orbis~2 after pretraining and surpasses it with self-rollout fine-tuning, while also probing better on Cityscapes and KITTI.
\end{itemize}

%% file: sec/3_related_work.tex
\section{Related Work}

\paragraph{Driving world models.}

Generative world models for autonomous driving predict future observations
conditioned on past frames and ego actions. Early works established the
paradigm with autoregressive token prediction~\cite{gaia1} and latent video
diffusion~\cite{drivedreamer,genad,gaia2}, scaling to large and diverse
driving data. Subsequent work has focused on long-horizon rollout.
Vista~\cite{vista} and Epona~\cite{epona} extend generation autoregressively
in VAE latent space, general-purpose foundation models~\cite{cosmos25,cosmos3}
support chunk-wise video extension, and Orbis~\cite{orbis} studies degradation over long horizons. Orbis~2~\cite{orbis2} moves prediction into DINOv2 feature space but learns a compact, 16-dimensional DINO-aligned latent for a high-level predictor, and generates pixels with a second predictor and tokenizer. They attribute stable long-horizon prediction to the compression. We revisit this conclusion and
predict in the full, uncompressed DINOv2 space.

\paragraph{Latent spaces for generation.}
Modern image and video generative models operate in the latent space of a
pretrained autoencoder rather than in pixels. Early work trained
autoregressive transformers on discrete VQ tokens~\cite{vqvae,vqgan}. Latent diffusion~\cite{lsgm,ldm} moved continuous diffusion into a compact
VAE latent space, a recipe since scaled by diffusion transformers~\cite{dit} and video models~\cite{videoldm,svd,wan}. Because these autoencoders are trained only for reconstruction, their latents carry little semantic structure, and widening them improves reconstruction at the cost of generation~\cite{vavae}.
This motivated work showing that semantic structure eases generative
modeling. 
REPA~\cite{repa} aligns intermediate diffusion features with a frozen DINOv2 encoder, accelerating convergence, and this has been extended to end-to-end VAE tuning~\cite{repae} and video~\cite{videorepa}. 
Others regularize the tokenizer latent toward foundation features~\cite{vavae,maetok,gaia2}. 
RAE~\cite{rae} takes this to its conclusion by dropping the learned encoder and diffusing directly in frozen DINOv2 features, thereby removing the trade-off between reconstruction and generation. HiDi brings this design to long-horizon world modeling.

% -------------- WORLD MODELS IN SEMANTIC SPACES ---------------- % 
\paragraph{World models in semantic space.}
A parallel line of work predicts the future directly in the feature space
of frozen foundation models. DINO-WM~\cite{dinowm} and
DINO-world~\cite{dinoworld} regress future DINOv2 patch features for
planning and dense forecasting, but they are deterministic and do not generate
pixel outputs. FlowWM~\cite{flowwm} makes feature-space prediction stochastic via
flow matching in DINOv3 space, evaluating short, fixed-horizon predictions
through frozen perception heads. Models that generate video typically
compress the features first: VideoRAE~\cite{videorae} and V-RAE~\cite{vrae}
generate fixed-length clips in compressed representation latents, while
Mira~\cite{mira}, CADRE~\cite{cadre}, and the abstract predictor of
Orbis~2~\cite{orbis2} roll out autoregressively in compressed DINO-aligned latents.
Closest to our work, RAE-NWM~\cite{raenwm} rolls out uncompressed DINOv2
features autoregressively for robot navigation, predicting one frame at a
time at a low resolution and frame rate. We show that its single-frame prediction target degrades rapidly in long-horizon driving rollouts, and that predicting chunks of frames resolves this (Sec.~\ref{sec:rollout}). To our knowledge, HiDi is the first
to perform long-horizon autoregressive generation in full DINOv2 space for
real-world driving.

% preamble

\newcommand{\cmark}{\textcolor{green!55!black}{\ding{51}}}
\newcommand{\xmark}{\textcolor{red!70!black}{\ding{55}}}

\paragraph{Exposure bias.}
\label{sec:exp_exposure}
Autoregressive models are trained on ground-truth context but condition on
their own outputs at inference, so errors compound over the
rollout~\cite{scheduledsampling}. In continuous-space imitation, this
compounding can be exponential in the number of steps~\cite{simchowitz},
and executing action chunks open-loop avoids it~\cite{zhang2026action}. Video models
reduce the mismatch by either corrupting the context during
training~\cite{diffusionforcing}, training on their own
rollouts~\cite{ross2011dagger,selfforcing,epona}, or generating chunk by
chunk~\cite{causvid,magi1}. Meanwhile feature-space navigation world models
predict one frame per step~\cite{nwm,raenwm}. We show that in both high- and low-dimensional feature spaces, rollout degradation is governed by the number of autoregressive steps set by the rollout stride, and that training on the model's own predictions with ground-truth targets, as in DaD~\cite{dad}, further slows it.

%% file: sec/2_methodology.tex
\section{Method}
\label{sec:method}

\begin{figure*}[t]
  \centering
  \includegraphics[width=\textwidth]{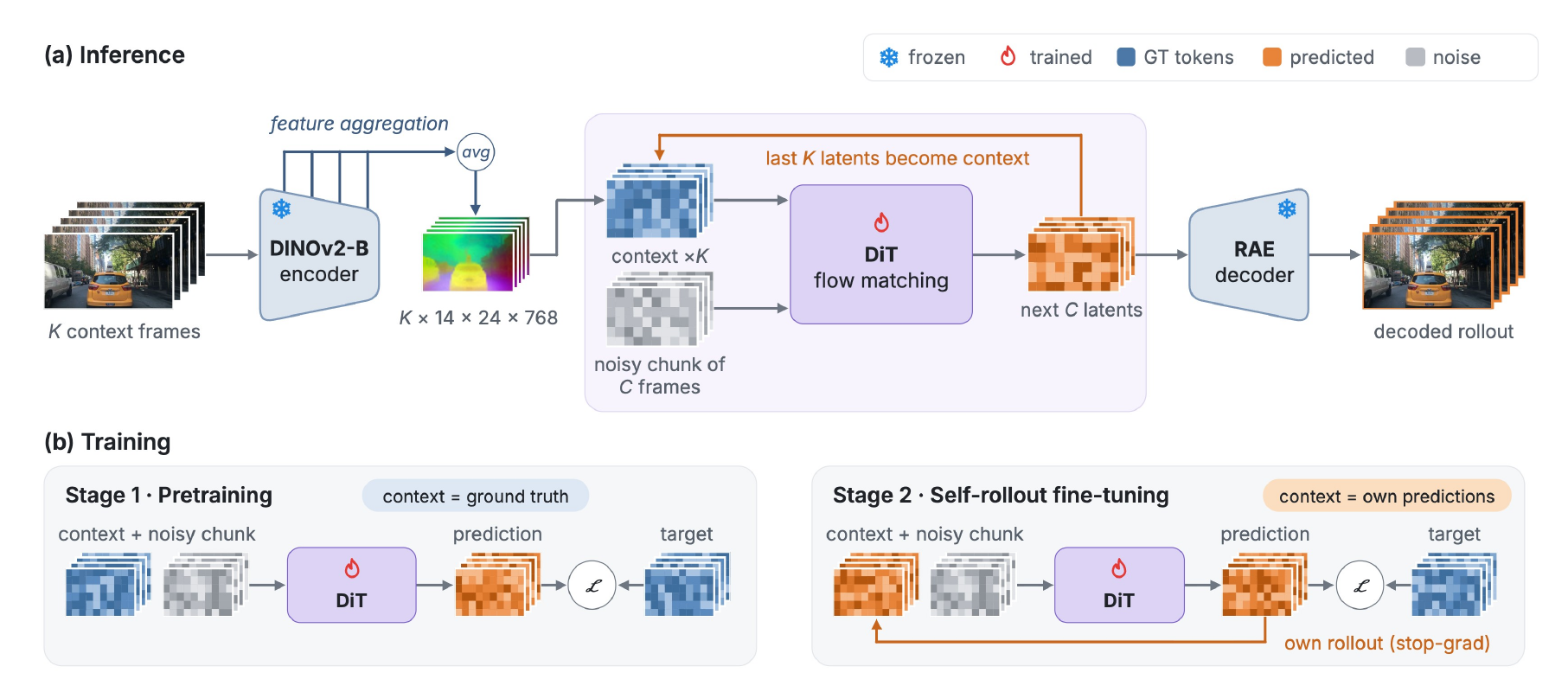}
\caption{\textbf{Overview of HiDi.} \textbf{(a)} A frozen DINOv2-B encoder
maps $K$ context frames to uncompressed $h \times w \times 768$ tokens
(averaged intermediate layers; $14 \times 24$ at $196 \times 336$,
$20 \times 37$ at $280 \times 518$). A Latent DiT jointly denoises $C$
future frames with flow matching, rolling out autoregressively with its last
$K$ predictions as context; a frozen RAE decoder renders pixels.
\textbf{(b)} Pretraining (Stage 1) uses ground-truth context; autoregressive
inference uses model predictions. Self-rollout fine-tuning (Stage 2) trains
partly on stop-gradient model rollouts, reducing exposure-bias. $K{=}5$, $C{=}20$.}
  \label{fig:overview}
\end{figure*}

\subsection{Formulation}
\label{subsec:formulation}

HiDi is an autoregressive world model that generates long-horizon rollouts
in the uncompressed feature space of DINOv2-B. An overview of our approach is presented in Figure \ref{fig:overview}.

Given the first $K$ frames $I_{1:K}$ of a driving video, our goal is to
predict the subsequent frames $I_{K+1:K+L}$ over a horizon $L$.
Each frame is encoded by a frozen DINOv2-B encoder with
registers~\cite{oquab2024dinov2,darcet2024registers}. Following the
multi-layer aggregation of RAEv2~\cite{raev2}, we combine several encoder
layers rather than using the final one alone. We average the patch tokens
of blocks 3, 6, 9, and 12, each passed through the encoder's final
LayerNorm without its affine parameters, giving
$z_t \in \mathbb{R}^{h \times w \times d}$ with $h = H/14$, $w = W/14$,
and $d = 768$. Averaging preserves the token
dimension, and we use this space as the latent representation without
further compression. We standardize each channel with normalization statistics computed on the training data. A separately trained decoder $\mathcal{D}$
maps generated latents back to pixels, $\hat{I}_t = \mathcal{D}(\hat{z}_t)$, and is
used only to decode predicted latents.

We model the conditional distribution of a chunk of $C$ future feature
frames given the $K$ most recent ones,
\begin{equation}
  p_\theta\!\left(z_{t+1:t+C} \,\middle|\, c_t\right),
  \qquad c_t = z_{t-K+1:t}.
\end{equation}
$C$ is the
longest window over which the model receives supervision during pretraining.

\paragraph{Autoregressive rollout.}
The model is trained to generate $C$ frames at a time. To reach horizon $L \gg C$, we apply the model autoregressively with a rollout stride $S \le C$: each step predicts $C$ frames and commits the first $S$. Starting from the
encoded ground-truth context $\hat{c}_{K} = z_{1:K}$, at step $n$ we sample
\begin{equation}
  \hat{z}_{t_n+1:t_n+C} \sim p_\theta\!\left(\cdot \,\middle|\, \hat{c}_{t_n}\right),
  \qquad t_n = K + nS,
\end{equation}
append its first $S$ frames to the sequence and form the next context
$\hat{c}_{t_{n+1}}$ from the last $K$ committed frames. This continues until
$t_n \geq K + L$. By default $S = C$, so all predicted frames are committed.

\paragraph{Training and inference context.}
The two regimes are dependent on different inputs. During training, the context
$c_t$ is always drawn from the data distribution $c_t \sim q_{\text{data}}$.
During rollout, once $nS \geq K$, the context $\hat{c}_{t_n}$ consists
entirely of the model's own predictions, $\hat{c}_{t_n} \sim q_\theta^{(n)}$,
a distribution that depends on $\theta$ and on the rollout step $n$.
Sec.~\ref{subsec:self_rollout} returns to this distinction.

\paragraph{Pixel decoder.}
The decoder $\mathcal{D}$ is a ViT-XL trained following
RAE~\cite{rae}, with L1, LPIPS, and adversarial losses and
noise augmentation on its input features. We refer to the frozen encoder
and this decoder together as the \emph{HiDi Tokenizer}; its training is
described in Sec.~\ref{sec:exp_training}.

\subsection{Flow Matching World Model}
\label{subsec:fm_wm}

\paragraph{Objective.}
We model $p_\theta(z_{t+1:t+C} \mid c_t)$ with flow
matching~\cite{lipman2023flow,liu2022rectified}. Let $x = z_{t+1:t+C}$
denote the target chunk. We construct the interpolant
$x^\tau = (1-\tau)\,x + \tau\,\epsilon$ with $\epsilon \sim \mathcal{N}(0, I)$
and a single $\tau \in (0,1]$ shared by all $C$ frames, so the chunk is
denoised jointly. The network $f_\theta$ predicts the clean
chunk~\cite{li2025jit}, $\hat{x} = f_\theta(x^\tau, \tau, c_t)$, which we
convert to a velocity $\hat{v} = (x^\tau - \hat{x})/\tau$ and train with
\begin{equation}
  \mathcal{L}_{\text{FM}} =
  \mathbb{E}_{x,\, c_t,\, \tau,\, \epsilon}
  \big\| \hat{v} - (\epsilon - x) \big\|_2^2 ,
\end{equation}
clamping $\tau \geq 0.05$ in the denominator. We sample $\tau$ from a
logit-normal distribution and apply the dimension-dependent shift
of~\cite{esser2024sd3},
$\tau \leftarrow s\tau / (1 + (s-1)\tau)$, keeping $s = 7$ from the
ImageNet configuration of~\cite{rae}.

\paragraph{Architecture.}
$f_\theta$ is a LightningDiT~\cite{vavae} transformer of pre-norm
blocks with RMSNorm, QK-normalized attention, and SwiGLU MLPs. Context and
target are processed as one token sequence: the $C \cdot hw$ noisy target
tokens, the $K \cdot hw$ clean context tokens, and the flow time $\tau$,
embedded with Gaussian Fourier features into four tokens.
The sequence also contains five learned tokens that act as
registers~\cite{darcet2024registers}.
All tokens attend to each other in every block, and conditioning on $\tau$
and $c_t$ happens entirely through attention, without AdaLN modulation. We
use 3D axial RoPE~\cite{su2024roformer} over $(t, h, w)$, with context
frames at temporal positions $0, \dots, K-1$ and target frames at
$K, \dots, K+C-1$. A linear head maps only the target tokens back to
$\mathbb{R}^{d}$. Unlike~\cite{rae}, we use no separate wide head;
the backbone width already exceeds the token dimension $d$, which is the
condition that head addresses. Full architecture is in the supplementary material.

\paragraph{Chunked prediction.}
Within a chunk, all $C$ frames are denoised jointly from the same context,
so the model's own predictions re-enter as input only after every $S$
committed frames. A horizon of $L$ frames thus takes $\lceil L/S \rceil$
autoregressive steps; with the default $S = C$, the model conditions on its
own outputs $C$ times less often than with single-frame prediction.
This parallels action chunking in imitation learning, where executing predicted chunks without intermediate feedback prevents errors from compounding exponentially with the horizon, provided the open-loop dynamics are stable~\cite{zhang2026action}. Chunking may also improve each step, since joint
denoising learns consistency within a chunk directly.
Sec.~\ref{sec:rollout} separates the two effects by varying $S$ at fixed $C$
and finds that the reduction in autoregressive steps accounts for most of the gain.

\paragraph{Sampling.}
At inference, each chunk is generated with 20 Euler steps without
classifier-free guidance.

\subsection{Self-Rollout Fine-tuning}
\label{subsec:self_rollout}

Chunking reduces how often the model conditions on its own predictions;
self-rollout fine-tuning makes it more robust when it does. At inference,
HiDi's predicted frames become the context for subsequent chunks, while
during pretraining it only sees ground-truth context. This is the exposure
bias of autoregressive generation~\cite{scheduledsampling}. Analogous to
DAgger~\cite{ross2011dagger}, and closest to Data as
Demonstrator~\cite{dad}, which trains a multi-step predictor on its own
predictions with ground-truth targets, self-rollout fine-tuning narrows this gap by training on generated context, which approximates the inference-time context, for a fraction of steps.
From ground-truth context, we generate one chunk with a 4-step
Euler solver without gradients, and its last $K$ frames serve as context
for predicting the ground-truth next chunk with the flow matching
objective. Since the target is the ground truth continuation, the objective favors
returning toward the data trajectory over extending the model's own
errors. We apply self-rollout as a separate finetuning stage after
pretraining (Sec.~\ref{sec:exp_training}), replacing the ground-truth
context in half of the training steps; it thus covers one rollout step.

%% file: sec/4_experiments.tex
% Requires in preamble:
%   \usepackage{booktabs}
%   \usepackage{adjustbox}
%   \usepackage{xcolor}
%   \newcommand{\stk}[2][c]{\begin{tabular}[c]{@{}#1@{}}#2\end{tabular}}
%   \red{...} macro for placeholders
%
% STRUCTURE: 4.1 datasets & training, 4.2 evaluation protocol, 4.3 long-horizon generation,
%            4.4 exposure bias vs dimensionality, 4.5 representation probing.
%            Supplementary list at the end of this file.
%
% PENDING RESULTS (all marked \red in the text):
%   1. Self-rollout on the 280x518 model: Tab. main (last row), Fig. 3, teaser, Sec. 4.3 + 4.4 text.
%   2. HiDi speed at 280x518, NFE 20: Tab. baselines, Sec. 4.3 efficiency paragraph, teaser.
%   3. Final depth probe (block 24); DINOv2-B last layer and FAE-16 probes under the BN+cosine setup.
%   4. Orbis 2 probe under our setup (then update Tab. probe and Sec. 4.5 text).
%   5. Truncated-rollout numbers under the final protocol (Sec. 4.4).
%   6. Qualitative figure; user study (optional).

\section{Experiments}
\label{sec:experiments}

% ==================================================================
\subsection{Datasets and Training Details}
\label{sec:exp_training}

\paragraph{Pretraining data.}
We train on the publicly available part of the Orbis~2 training set~\cite{orbis2}: 3{,}418 hours of driving video from BDD100K~\cite{bdd100k}, OpenDV~\cite{genad} and PhysicalAI-AV~\cite{physicalai}, about 40\% less than Orbis~2 uses. All videos are sampled at 10\,Hz, and a training clip starts every 5 frames, giving about 22.4M clips. The per-source hours are listed in the supplementary material.

\paragraph{Model and pretraining.}
Our main model, HiDi, uses 28 transformer blocks of width 1152 with 16 heads (${\sim}$454M parameters). It operates on the $14{\times}24$ grid of DINOv2-B tokens at resolution $196{\times}336$, conditions on $K{=}5$ context frames (0.5\,s), and predicts chunks of $C{=}20$ frames, and is rolled out with stride $S{=}C$. We train for one epoch (87.5K steps, batch size 256, ${\sim}$22.4M clips) with Muon~\cite{muon} for matrix-shaped weights and AdamW for all others, using a warmup--stable--decay schedule with a peak learning rate of $4{\times}10^{-4}$. Pretraining takes ${\sim}$1{,}500 Nvidia GH200 GPU-hours (23\,h on 64 GPUs, 24\% MFU). After pretraining at resolution $196{\times}336$, we fine-tune HiDi at resolution $280{\times}518$ ($20{\times}37$ tokens) for 20K steps with a fresh optimizer and a warmup--stable--decay schedule. Full hyperparameters are in the supplementary material.

\paragraph{Post-training.}
 We then apply self-rollout fine-tuning to the high-resolution model for another 20K steps with the same fine-tuning protocol. With probability $p{=}0.5$, the ground-truth context is replaced by the model's own prediction, generated with 4 sampling steps and without gradient (Sec.~\ref{subsec:self_rollout}). To alleviate overfitting to the dominant modes of the training data, this stage also uses the nuPlan (79.1\,h) and nuScenes (3.8\,h) training splits. 

\paragraph{HiDi Tokenizer.}
We refer to our encoder--decoder pair as the \emph{HiDi Tokenizer}. The encoder is the frozen DINOv2-B with registers~\cite{oquab2024dinov2,darcet2024registers} with multi-layer aggregation as described in Sec.~\ref{subsec:formulation}. The decoder is a ViT-XL (415M parameters) trained following RAE~\cite{rae} with L1, LPIPS, and an adversarial loss with a DINO discriminator, adding noise $\sigma{\sim}\mathcal{U}[0, 0.8]$ to its input features. We train the decoder for 16 epochs on ${\sim}$525K frames, a fifth of the tokenizer training data of Orbis~2~\cite{orbis2} and fine-tune it for 8 epochs at $280{\times}518$. Tab.~\ref{tab:tokenizers} compares the HiDi Tokenizer with the Orbis and Orbis~2 tokenizers: keeping the full 768-dimensional tokens gives a much higher reconstruction ceiling than their compact latents. Multi-layer aggregation matters as well: at $280{\times}518$, decoding from the last layer alone raises rFVD from 11.59 to 195.46 (full comparison in the supplementary material).

\begin{table}[t]
\centering
\caption{\textbf{Tokenizer reconstruction quality} on 800 randomly sampled evaluation clips of 160 frames (200 each from BDD, nuPlan, nuPlan-turns and nuScenes validation sets). Keeping the full 768-dimensional DINOv2-B tokens gives the HiDi Tokenizer a much higher reconstruction ceiling than the compact latents of Orbis and Orbis~2. Resolutions differ slightly (280$\times$518 vs.\ 288$\times$512) to match each encoder's patch size.}
\label{tab:tokenizers}
\footnotesize
\setlength{\tabcolsep}{2.5pt}
\begin{adjustbox}{max width=\linewidth}
\begin{tabular}{@{}lccccccc@{}}
\toprule
Tokenizer & Res. & \stk{Latent\\shape} & rFVD$\downarrow$ & rFID$\downarrow$ & PSNR$\uparrow$ & SSIM$\uparrow$ & LPIPS$\downarrow$ \\
\midrule
Orbis (quant.)    & 288$\times$512 & 18$\times$32$\times$32  & 488.70 & 9.30 & 24.22 & 0.728 & 0.245 \\
Orbis (cont.)     & 288$\times$512 & 18$\times$32$\times$32  & 32.70  & 5.22 & 27.50 & 0.819 & 0.163 \\
Orbis 2 (detail)  & 288$\times$512 & 18$\times$32$\times$16  & 20.90  & 4.25 & 28.44 & 0.829 & 0.131 \\
HiDi Tokenizer    & 280$\times$518 & 20$\times$37$\times$768 & \textbf{11.59} & \textbf{0.76} & \textbf{32.63} & \textbf{0.927} & \textbf{0.060} \\
\bottomrule
\end{tabular}
\end{adjustbox}
\end{table}

% ==================================================================
\subsection{Evaluation Protocol}
\label{sec:exp_eval}

\paragraph{Baselines.}
We compare against Vista~\cite{vista}, Epona~\cite{epona}, Cosmos Predict~2.5 (driving)~\cite{cosmos25}, Cosmos~3 Nano~\cite{cosmos3}, Orbis~\cite{orbis} and Orbis~2~\cite{orbis2} (Tab.~\ref{tab:baselines}), using their public checkpoints. Each model uses its default context length and sampling settings, including classifier-free guidance where applicable. All generation is unconditional. Every baseline is re-evaluated under the protocol below, so numbers differ from those in the original papers.

\paragraph{Visual quality and long-horizon stability.}
We evaluate on four sets of 800 clips each: BDD (BDD100K validation set), nuPlan (the nuPlan validation clips used by Orbis~2), nuPlan-turns (nuPlan validation clips with a heading change of at least $128^\circ$) and nuScenes (validation set). Clips are selected deterministically, and the lists will be released. Every model starts generating at the same frame and receives as many preceding ground-truth frames as its native context requires; HiDi conditions on 5 frames (0.5\,s). Models generate 16\,s of video, and we report FVD~\cite{fvd} over the first 6\,s (FVD 6s) and over all 16\,s (FVD 16s). Since Orbis runs at 5\,Hz, its 6\,s and 16\,s correspond to 30 and 80 frames; all other models run at 10\,Hz. FVD uses an I3D network on frames resized to $224{\times}224$, matching the evaluation protocol of Orbis~2. To measure degradation over the rollout, we also compute FVD on four consecutive 4\,s windows (Fig.~\ref{fig:windowed_fvd}) and summarize it by the slope, (window~4 $-$ window~1)$/3$, following Orbis~2~\cite{orbis2}. All results come from a single run with a fixed seed.

\paragraph{Representation quality.}
Following Orbis~2~\cite{orbis2}, we probe intermediate features of the predictor with a linear head for semantic segmentation on Cityscapes~\cite{cityscapes} (mIoU) and for depth estimation on KITTI~\cite{kitti} (RMSE). For HiDi we take the output of block 24 of 28, the fourth block from the end as in Orbis~2. The head is a batch normalization followed by a $1{\times}1$ convolution, trained for 50 epochs with AdamW at a learning rate of $3{\times}10^{-4}$ with cosine decay; we report the final epoch. Further details are in the supplementary material.

\paragraph{Efficiency.}
We measure generation throughput as frames generated per second over a full 16\,s rollout at batch size 1, including decoding to pixels, on a single Nvidia GH200 GPU, using the same sampling settings as for FVD. Orbis~2~\cite{orbis2} and HiDi are compiled with \texttt{torch.compile}.

% Optional, if the user study goes in:
% \paragraph{User study.} \red{15} participants each compare \red{20} pairs of rollouts from different models
% on the same clip and choose the more realistic one (details in the supplementary material).

\begin{table}[t]
\centering
\caption{\textbf{Baselines.} Params: generative model only, excluding the tokenizer. FPS: generated frames per second for a 16\,s rollout on a single GH200 at batch size 1, including decoding. Ctx.\ frames: frames the model conditions on. $^\ddagger$Hours not reported; overlaps with our nuPlan and nuScenes evaluation domains. $^\S$8B reasoner + 8B generator.}
\label{tab:baselines}
\small
\setlength{\tabcolsep}{3pt}
\begin{adjustbox}{max width=\linewidth}
\begin{tabular}{@{}lcccccc@{}}
\toprule
Method & Params & \stk{Train\\data (h)} & Res. & FPS & \stk{Ctx.\\frames} & NFE \\
\midrule
Vista~\cite{vista}                           & 1.65B      & 1{,}735               & 576$\times$1024 & 0.37 & 1  & 50 \\
Epona~\cite{epona}                           & 2.6B       & \stk{nuPlan +\\nuScenes$^\ddagger$} & 512$\times$1024 & 0.26 & 10 & 100 \\
Cosmos Predict 2.5 (driving)~\cite{cosmos25} & 2B         & n/a                                 & 704$\times$1280 & 0.18 & 5  & 35 \\
Cosmos 3 Nano~\cite{cosmos3}                 & 16B$^\S$   & n/a                                 & 720$\times$1280 & 0.52 & 1  & 35 \\
Orbis~\cite{orbis}                           & 0.51B      & 280                                 & 288$\times$512  & 0.33 & 5  & 30 \\
Orbis 2~\cite{orbis2}                        & 1.07B      & 5{,}890                             & 288$\times$512  & 2.21 & 21  & 30+20 \\
\midrule
HiDi (ours)                               & 0.45B      & 3{,}418                             & 280$\times$518  & \textbf{4.64} & 5 & 20 \\
\bottomrule
\end{tabular}
\end{adjustbox}
\end{table}

% ==================================================================

\subsection{Long-Horizon Generation}
\label{sec:exp_main}

\begin{figure*}[t]
\centering
\includegraphics[width=\textwidth]{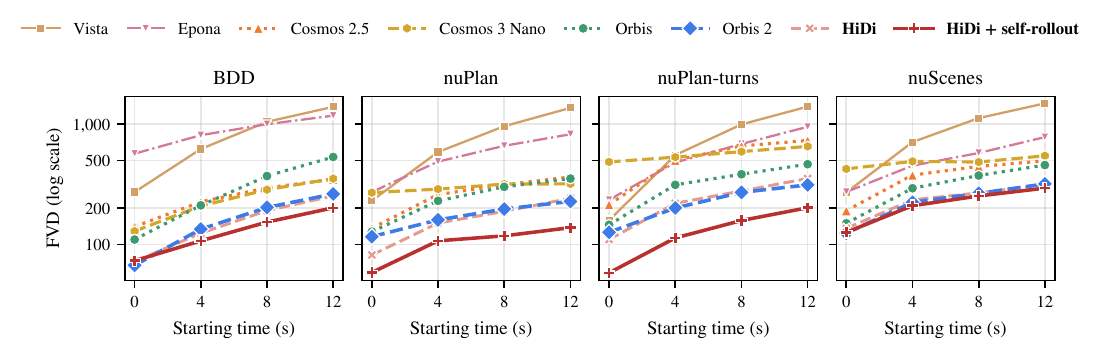}
\caption{\textbf{Long-horizon degradation.} FVD$\downarrow$ (log scale) over
four consecutive 4\,s windows of 16\,s rollouts (all models evaluated under
the same protocol). The rise across windows measures how quickly quality
degrades~\cite{orbis2}. HiDi closely tracks Orbis~2, the strongest baseline. \hidisr achieves the lowest FVD throughout nuPlan and nuPlan-turns, and after the first window on BDD and nuScenes.}
\label{fig:windowed_fvd}
\end{figure*}

\paragraph{Main comparison.}
Tab.~\ref{tab:main} reports FVD on the four evaluation sets, and Fig.~\ref{fig:windowed_fvd} shows how it evolves over the rollout. With pretraining and high-resolution fine-tuning alone, HiDi is on par with Orbis~2, the strongest baseline, while using a single predictor with less than half the parameters and about 40\% less training data. It is significantly better at 6\,s on nuPlan (78.9 vs.\ 103.3) and at 16\,s on BDD (93.5 vs.\ 100.4), within a few points on BDD and nuPlan-turns at 6\,s, and behind on nuScenes and at 16\,s on nuPlan and nuPlan-turns. All other baselines are far behind both models at 16\,s.

Self-rollout fine-tuning makes \hidisr the best model in all eight columns.
Relative to Orbis~2, FVD at 16\,s drops by 26\% on BDD, 32\% on nuPlan, 41\%
on nuPlan-turns and 10\% on nuScenes, and on the two nuPlan sets FVD at 6\,s
roughly halves (56.9 vs.\ 103.3 and 55.2 vs.\ 115.5) from self-rollout fine-tuning.

\paragraph{Degradation over the rollout.}
Fig.~\ref{fig:windowed_fvd} breaks the 16\,s rollouts into four 4\,s windows. Vista and Epona degrade the fastest, and the Cosmos models and Orbis start from a higher FVD and stay above Orbis~2 and HiDi throughout. HiDi follows Orbis~2 closely in every window. \hidisr has the lowest FVD in every window on nuPlan and nuPlan-turns, from the second window onward on BDD, and in the last two windows on nuScenes. Self-rollout also slows the degradation itself: compared with HiDi, the FVD slope decreases on all four sets by up to 50\% (e.g.\ from 81.2 to 48.0 on nuPlan-turns), and it is lower than that of Orbis~2 on all four sets.

\paragraph{Efficiency.} HiDi generates 4.6 frames per second at $280{\times}518$ on a single GPU, $2.1\times$ faster than Orbis~2 and $9$--$26\times$ faster than the other baselines (Tab.~\ref{tab:baselines}). At $196{\times}336$ it runs at 17 frames per second, faster than real time.

% \paragraph{Qualitative results.}
% \red{[Fig.~\ref{fig:qualitative}: what the rollouts show at 8--16\,s for HiDi vs.\ Orbis~2 and Cosmos; name the failure mode of each baseline.]}

\begin{table*}[t]
\centering
\caption{\textbf{Long-horizon generation.} FVD$\downarrow$ over the first 6\,s and over all 16\,s of each rollout, on 800 clips per evaluation set. All baselines are re-evaluated under the same protocol. HiDi is pretrained at 196$\times$336 and fine-tuned at 280$\times$518; \hidisr adds self-rollout fine-tuning. $^*$Orbis generates at 5\,Hz. $^\dagger$Fine-tuned with additional nuPlan and nuScenes training data. Best in \textbf{bold}, second \underline{underlined}.}
\label{tab:main}
\small
\setlength{\tabcolsep}{5pt}
\begin{adjustbox}{max width=\textwidth}
\begin{tabular}{@{}lcccccccc@{}}
\toprule
& \multicolumn{2}{c}{BDD} & \multicolumn{2}{c}{nuPlan} & \multicolumn{2}{c}{nuPlan-turns} & \multicolumn{2}{c}{nuScenes} \\
\cmidrule(lr){2-3} \cmidrule(lr){4-5} \cmidrule(lr){6-7} \cmidrule(l){8-9}
Method & FVD 6s & FVD 16s & FVD 6s & FVD 16s & FVD 6s & FVD 16s & FVD 6s & FVD 16s \\
\midrule
Vista                         & 255.2 & 431.0 & 250.4 & 493.1 & 174.6 & 421.8 & 296.5 & 540.8 \\
Epona                         & 529.6 & 613.6 & 306.5 & 440.0 & 256.9 & 383.3 & 281.7 & 368.9 \\
Cosmos Predict 2.5 (driving)  & 101.2 & 125.7 & 125.5 & 175.3 & 193.9 & 330.6 & 181.8 & 240.5 \\
Cosmos 3 Nano                 & 117.2 & 151.7 & 235.7 & 232.1 & 433.5 & 463.8 & 404.2 & 378.3 \\
Orbis$^*$                     & 117.4 & 217.2 & 149.3 & 214.4 & 170.5 & 255.2 & 189.6 & 300.0 \\
Orbis 2                       & \underline{60.1} & 100.4 & 103.3 & \underline{113.4} & 115.5 & \underline{155.7} & \underline{131.4} & 165.5 \\
\midrule
HiDi (ours)                & 63.8 & \underline{93.5} & \underline{78.9} & 118.6 & \underline{112.5} & 168.1 & 142.7 & \underline{169.0} \\
HiDi + self-rollout $^\dagger$ (ours)   & \textbf{59.0} & \textbf{74.1} & \textbf{56.9} & \textbf{77.0} & \textbf{55.2} & \textbf{91.6} & \textbf{128.4} & \textbf{149.5} \\
\bottomrule
\end{tabular}
\end{adjustbox}
\end{table*}

% % NOTE: the current PDF still plots the old HiDi (196x336) and the old SR model. Regenerate with
% % HiDi 280x518 and \hidisr 280x518 once the SR windows are in, then finish the caption.
% \begin{figure*}[t]
% \centering
% \includegraphics[width=\textwidth]{figures/fig3_windowed_fvd_log.pdf}
% \caption{\textbf{Long-horizon degradation.} FVD$\downarrow$ (log scale) over four consecutive 4\,s windows of 16\,s rollouts on BDD, nuPlan, nuPlan-turns and nuScenes (all baselines evaluated under the same protocol). The rise across windows measures how quickly quality degrades over the rollout~\cite{orbis2}. HiDi matches the strongest baseline, Orbis~2, while degrading at a similar rate. With self-rollout fine-tuning, \hidisr has the lowest FVD in every window on nuPlan and nuPlan-turns and degrades more slowly than HiDi on all four sets.}
% \label{fig:windowed_fvd}
% \end{figure*}

\begin{figure*}[t]
\centering
\includegraphics[width=\textwidth]{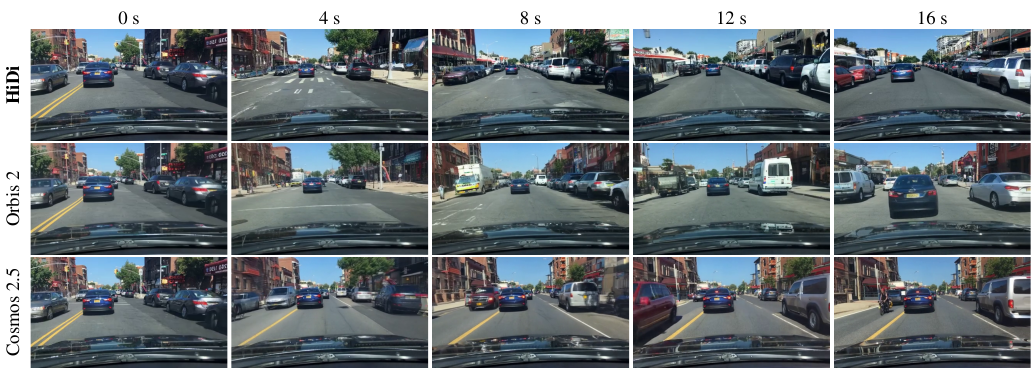}
\caption{\textbf{Qualitative long-horizon rollouts on BDD} from the same context, at 0--16\,s. \hidisr and Orbis~2 both produce sharp, plausible rollouts with sustained ego-motion over the full 16\,s horizon. Cosmos~2.5 stalls after ${\sim}$8\,s.}
\label{fig:qualitative}
\end{figure*}

% HiDi + self-rollout and Orbis 2 both produce sharp, plausible ==================================================================

\begin{figure}[t]
\centering
\includegraphics[width=\linewidth]{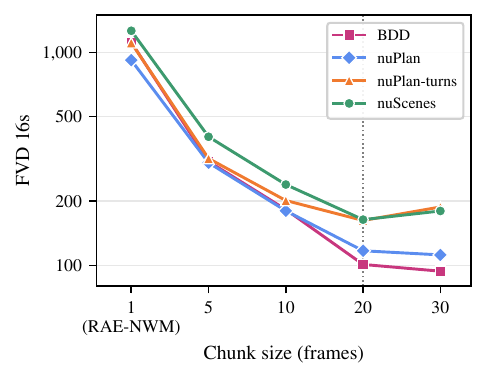}
\caption{\textbf{Fewer autoregressive steps, less degradation.} FVD$\downarrow$ at 16\,s versus chunk size $C$ ($S{=}C$), all trained with HiDi. $C{=}1$ is the time-shifted target of RAE-NWM~\cite{raenwm}; plain next-frame prediction (985--1411) is omitted.}
\label{fig:chunk_ablation}
\end{figure}

\subsection{Rollout Stability Without Compression}
\label{sec:rollout}
\label{subsec:chunk_ablation}

Orbis~2~\cite{orbis2} reports that predicting directly in the
768-dimensional DINO space yields rollouts that degrade progressively and
attributes this to the dimensionality of the space. We find instead that
the degradation is primarily governed by the number of autoregressive steps, and it appears in low-dimensional spaces as well. Chunked prediction, which reduces the number of steps, mitigates it in
both spaces. All models in this section share the architecture, data and
schedule of HiDi at $196{\times}336$ and differ only in the stated
factor.

\paragraph{Number of autoregressive steps.}
Fig.~\ref{fig:chunk_ablation} varies the number of frames $C$ predicted per step, rolling out each model with $S = C$. With the time-shifted single-frame target of NWM~\cite{nwm}, as used by RAE-NWM~\cite{raenwm, raev2}, rollouts collapse on driving data. FVD at 16\,s is between 920 and 1265 on the four sets, and plain next-frame prediction is no better (985--1411). Predicting chunks changes this: FVD at 16\,s falls to 304--402 for $C{=}5$, 180--240 for $C{=}10$ and 101--164 for $C{=}20$, roughly an 8--9$\times$ reduction over single-frame targets.
Beyond $C{=}20$ the gains saturate: $C{=}30$ is better on two sets and
worse on two (Fig.~\ref{fig:chunk_ablation}) at a higher cost per step,
so we use $C{=}20$.

\paragraph{Fewer steps, not better steps.}
Chunking reduces the number of autoregressive steps, and it could also
improve each step, since jointly denoising 20 frames requires modeling
longer-range temporal structure. To separate the two, we keep the weights of
the $C{=}20$ model fixed and vary the rollout stride: $S \in \{20, 15, 10, 5\}$
gives 8, 11, 16 and 32 autoregressive steps for a 16\,s rollout. FVD at 16\,s
rises steadily with the number of steps on BDD (101.0, 117.6, 163.7 and 293.0),
while FVD over the first 3\,s is unchanged between 8 and 11 steps (65.9 vs.\
65.1). At $S{=}5$, the model is close to the natively trained $C{=}5$ model at
the same 32 steps (293.0 vs.\ 307.7), so the number of autoregressive steps
accounts for over 90\% of the gain from $C{=}5$ to $C{=}20$, consistent with
error accumulating each time the model conditions on its own outputs. We note
that the abstract predictor of Orbis~2 commits a single 2\,Hz frame per step and
thus also requires 32 autoregressive steps for a 16\,s rollout, which is
consistent with the degradation it reports in full DINOv2 space.

\paragraph{Low-dimensional latents degrade too.}
To test whether compression is what stabilizes rollouts, we train the same model on a 16-dimensional latent (LoDi). Following FAE~\cite{gao2025fae}, a single attention layer compresses the HiDi features $48\times$, a feature decoder reconstructs them, and the pixel decoder is fine-tuned on the reconstructed features. Tab.~\ref{tab:lodi} compares $C{=}5$ and $C{=}20$ (with $S{=}C$) in both spaces. Because the two spaces have different decoders (LoDi's has a lower reconstruction ceiling, rFVD 176.0 vs.\ 21.2 at $196{\times}336$; supplementary material), we compare the ratio of FVD at 16\,s to FVD at 6\,s, which measures degradation relative to each model's own short-horizon quality. In both spaces, rollouts with more autoregressive steps degrade much faster (2.04 vs.\ 1.45 for HiDi, 2.43 vs.\ 1.75 for LoDi). Therefore, error accumulation over autoregressive steps is not specific to high-dimensional spaces, and reducing the number of steps mitigates it in both. At either chunk size, LoDi exhibits greater measured degradation than HiDi, alongside lower reconstruction fidelity and weaker semantic probe performance (supplementary material).

\paragraph{Context length and parameterization.}
Doubling the context to $K{=}10$ frames does not help: averaged over the four sets, FVD at 16\,s changes from 136.2 to 138.5. The gain comes from the prediction target, not from conditioning on more history. Likewise, v-prediction instead of x-prediction leaves FVD essentially unchanged.

\begin{table}[t]
\centering
\caption{\textbf{Exposure bias in high- and low-dimensional spaces.} FVD$\downarrow$ averaged over the four evaluation sets for the same model trained on the HiDi latent (768-d) and the LoDi latent (16-d), with $C{=}5$ and $C{=}20$ ($S{=}C$). All models: 196$\times$336, identical pretraining schedule. FVD 16s / FVD 6s measures degradation relative to each model's own short-horizon quality.}
\label{tab:lodi}
\small
\setlength{\tabcolsep}{4pt}
\begin{adjustbox}{max width=\linewidth}
\begin{tabular}{@{}llcccc@{}}
\toprule
Latent & Chunk & FVD 6s$\downarrow$ & FVD 16s$\downarrow$ & Slope$\downarrow$ & \stk{FVD 16s /\\FVD 6s} \\
\midrule
HiDi (768-d) & 5  & 162.8 & 332.7 & 252.0 & 2.04 \\
             & 20 & \textbf{94.0} & \textbf{136.2} & \textbf{71.0} & \textbf{1.45} \\
\midrule
LoDi (16-d)  & 5  & 352.2 & 857.3 & 679.5 & 2.43 \\
             & 20 & 218.6 & 383.5 & 236.3 & 1.75 \\
\bottomrule
\end{tabular}
\end{adjustbox}
\end{table}

% ==================================================================
\subsection{Representation Probing}
\label{sec:exp_probe}

% Numbers to update when the pending probes finish: HiDi depth (final run), DINOv2-B last layer and
% HiDi-encoder depth under our setup, Orbis 2 under our setup, FAE-16.
Tab.~\ref{tab:probe_internal} probes the predictors' intermediate features. The HiDi predictor reaches 61.6 mIoU, $+3.3$ above the Orbis~2 predictor, although Orbis~2 adds diffusion forcing specifically to improve its representations; with teacher forcing alone, as HiDi is trained, Orbis~2 reaches 55.0. The predictor also preserves the representation of its encoder, matching the multi-layer DINOv2-B features it is trained on. The per-class results reveal the largest deficits of Orbis 2’s abstract tokenizer on several rare classes. Relative to DINOv2-B, Orbis~2's 16-dimensional tokenizer loses heavily on rare object classes (train $-22$, bus $-14$, motorcycle $-8$, rider $-6$ IoU), whereas our encoder stays within about one point of the DINOv2-B results on these classes or above them. Accordingly, our largest per-class gains over the Orbis~2 predictor are on train ($+19$), rider ($+9$), motorcycle ($+9$) and bus ($+7$). Per-class results, additional depth metrics and per-block probes are in the supplementary material. Segmentation mIoU increases with depth, reaching 62.2 at the last block and surpassing the encoder the predictor is trained on (61.6; supplementary material).

\begin{table}[t]
\centering
\caption{\textbf{Probing internal representations.} Linear probes on intermediate features: semantic segmentation on Cityscapes and depth on KITTI. TF: teacher forcing; DF: diffusion forcing. Gray rows are frozen encoders. HiDi at $280{\times}518$. }
\label{tab:probe_internal}
\small
\setlength{\tabcolsep}{6pt}
\begin{adjustbox}{max width=\linewidth}
\begin{tabular}{@{}llcc@{}}
\toprule
Model & Training & mIoU$\uparrow$ & RMSE$\downarrow$ \\
\midrule
\textcolor{gray}{DINOv2-B (last layer)} & \textcolor{gray}{--} & \textcolor{gray}{59.91} & \textcolor{gray}{3.99} \\
\textcolor{gray}{DINOv2-B (multi-layer)}          & \textcolor{gray}{--} & \textcolor{gray}{61.60}  & \textcolor{gray}{3.89} \\
\midrule
Orbis$^\dagger$    & TF      & 52.39 & 4.321 \\
Orbis 2$^\dagger$  & TF      & 55.01 & 4.355 \\
Orbis 2$^\dagger$  & DF + TF & 58.29 & 4.157 \\
HiDi (ours)     & TF      & \textbf{61.60} & \textbf{3.67} \\
\bottomrule
\end{tabular}
\end{adjustbox}
\end{table}

% ==================================================================
% SUPPLEMENTARY (not in main text):
%   - Per-source training hours; full hyperparameters for pretraining, high-res and SR stages.
%   - Tokenizer: 196x336 rows, last-layer variants, LoDi / FAE-16 rows (with and without decoder fine-tuning).
%   - Baseline settings: checkpoints, context lengths, guidance scales, Cosmos 2.5 frame-rate conversion,
%     Orbis 2 sampling steps, Epona dummy poses.
%   - Per-dataset chunk and context tables; chunk-ablation windows.
%   - Probing: protocol details (single frame repeated, tau = 0.02), per-class IoU table, per-block results,
%     AbsRel / delta_1, learning-rate sweep.
%   - Scaling across model sizes (to be re-run); v- vs x-prediction; 2-epoch model.
%   - FVD-DINO; nuPlan-straight; user study details.

%% file: sec/6_conclusion.tex
\section{Conclusion}
\label{sec:conclusion}

HiDi demonstrates that learned feature compression is not necessary for
long-horizon autoregressive driving generation. A single flow matching
transformer generates 16\,s of driving video directly in the
768-dimensional feature space of a frozen DINOv2-B encoder, without a
second predictor or task-specific encoder training. Short-chunk rollouts
degrade in both 768- and 16-dimensional spaces, while longer prediction
chunks reduce degradation in both. Holding the predictor fixed, increasing
rollout stride also substantially improves long-horizon quality.
With less than half the predictor parameters and approximately 40\% fewer
driving-video training hours, HiDi achieves generation quality comparable
to Orbis~2. The subsequent self-rollout fine-tuning stage improves 16\,s FVD on all four
evaluation sets. Separately, linear probes show that the pretrained
predictor preserves its encoder's semantic representation quality, with
particularly strong gains over Orbis~2 on several rare object classes.

\paragraph{Limitations.}
We study video pretraining; action conditioning and
closed-loop evaluation remain future work. Our generation evaluation
relies on FVD, which can be noisy at limited sample sizes and does not
directly establish physical or semantic consistency over long rollouts.

%% file: sec/X_suppl.tex
\clearpage
\setcounter{page}{1}
\maketitlesupplementary

% Supplementary sections are lettered (A, B, ...) and restart the counter.
\setcounter{section}{0}
\renewcommand{\thesection}{\Alph{section}}
\setcounter{table}{0}
\renewcommand{\thetable}{S\arabic{table}}
\setcounter{figure}{0}
\renewcommand{\thefigure}{S\arabic{figure}}

% Items in \red{...} still need a number or a check before release.

% ==================================================================
\section{Implementation Details}
\label{sec:supp_impl}

\subsection{Architecture}
\label{sec:supp_arch}

\begin{figure*}[t]
\centering
\includegraphics[width=\textwidth,page=1]{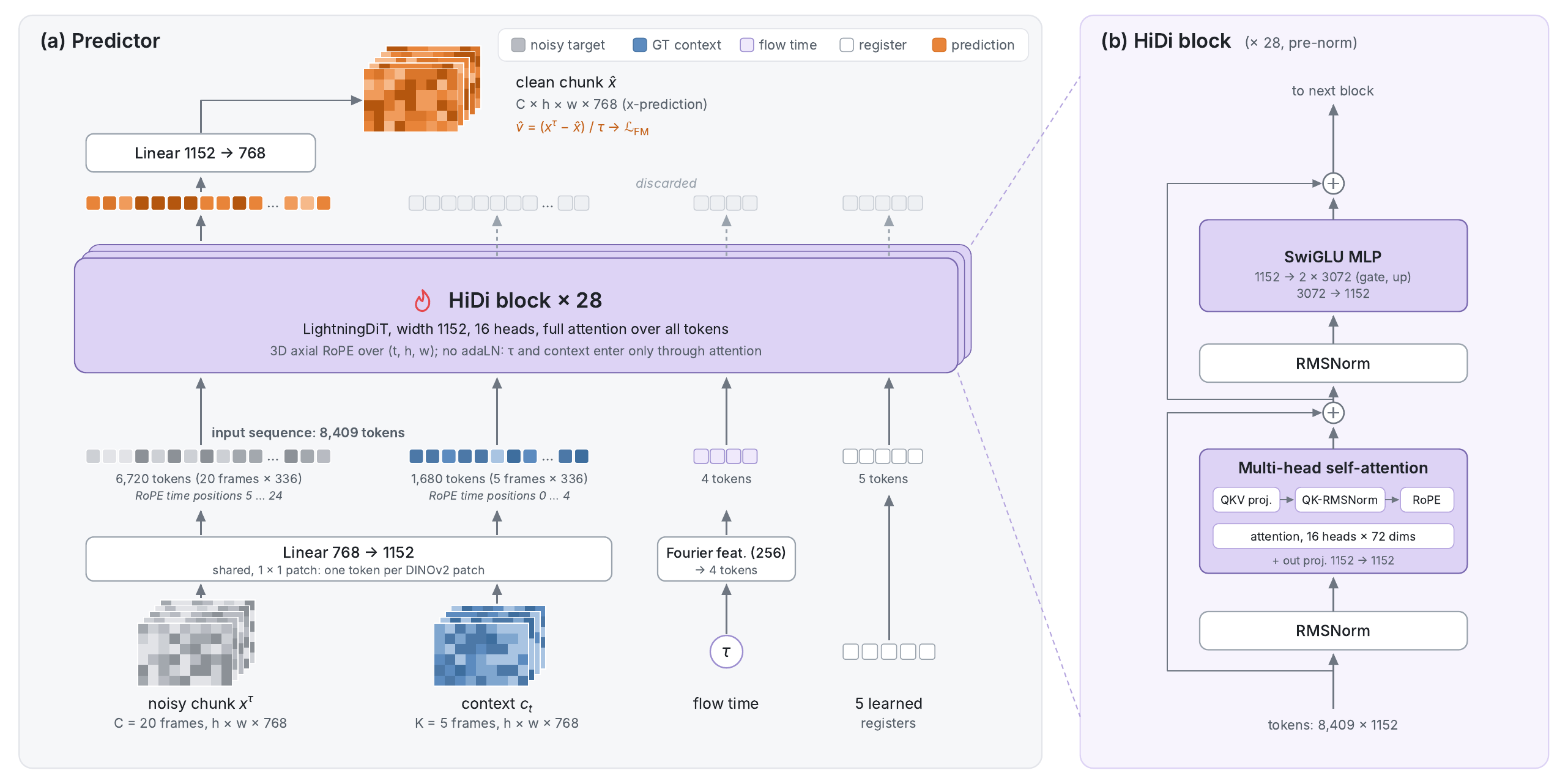}
\caption{\textbf{HiDi predictor.} \textbf{(a)} Noisy target tokens ($C{=}20$ frames), clean context tokens ($K{=}5$), four flow-time tokens and five learned register tokens form one sequence of 8{,}409 tokens at $196{\times}336$. A shared linear layer embeds each DINOv2 patch as one token; 28 LightningDiT blocks attend over all tokens, with 3D axial RoPE over $(t,h,w)$ and no adaLN, so the flow time and context condition the model only through attention. Only the target tokens are mapped back to 768 dimensions, predicting the clean chunk. \textbf{(b)} Each block uses pre-norm RMSNorm, multi-head self-attention with QK-normalization and RoPE, and a SwiGLU MLP.}
\label{fig:supp_arch}
\end{figure*}

\cref{fig:supp_arch} and \cref{tab:supp_arch} detail the architecture of the HiDi predictor (\cref{subsec:fm_wm}).

 Context and target tokens, four flow-time tokens and five learned register tokens form a single sequence; all tokens attend to each other in every block, and the flow time and context condition the model only through attention. In the released code, the register tokens are implemented as action and relative-time conditioning tokens, which are constant without action inputs.

\begin{table}[H]
\centering
\caption{\textbf{HiDi predictor architecture.}}
\label{tab:supp_arch}
\footnotesize
\setlength{\tabcolsep}{4pt}
\begin{tabular}{@{}ll@{}}
\toprule
Backbone & LightningDiT~\cite{vavae}, pre-norm \\
Blocks / width / heads & 28 / 1152 / 16 (head dim.\ 72) \\
MLP & SwiGLU, hidden width 3072 ($\tfrac{2}{3}\cdot 4 \cdot 1152$) \\
Normalization & RMSNorm, QK-normalized attention \\
Patch size & $1{\times}1$ (one token per DINOv2 patch) \\
Input / output projection & linear $768 \to 1152$ / linear $1152 \to 768$ \\
Positional encoding & 3D axial RoPE over $(t,h,w)$ \\
Flow-time embedding & Gaussian Fourier features (256), 4 tokens \\
Register tokens & 5 \\
Context / target frames & $K{=}5$ / $C{=}20$ \\
Sequence length & 8{,}409 ($196{\times}336$), 18{,}509 ($280{\times}518$) \\
Prediction target & clean chunk ($x$-prediction) \\
Parameters & 454M \\
\bottomrule
\end{tabular}
\end{table}

\subsection{Training Hyperparameters}
\label{sec:supp_hparams}

\cref{tab:supp_hparams} lists the hyperparameters of the three training stages (\cref{sec:exp_training}). Matrix-shaped weights are optimized with Muon~\cite{muon} (Nesterov momentum 0.95, Polar Express orthogonalization coefficients), all other parameters with AdamW. 

\begin{table}[H]
\centering
\caption{\textbf{Training hyperparameters} of the three stages.}
\label{tab:supp_hparams}
\footnotesize
\setlength{\tabcolsep}{3pt}
\begin{adjustbox}{max width=\linewidth}
\begin{tabular}{@{}lccc@{}}
\toprule
& Pretraining & High-res. & Self-rollout \\
\midrule
Resolution         & 196$\times$336 & 280$\times$518 & 280$\times$518 \\
Initialization     & scratch & pretrained & high-res. \\
Steps              & 87{,}539 & 20{,}000 & 20{,}000 \\
Batch size         & 256 & 256 & 256 \\
Peak / final LR    & $4{\times}10^{-4}$ / $4{\times}10^{-5}$ & $4{\times}10^{-4}$ / $4{\times}10^{-5}$ & $4{\times}10^{-4}$ / $4{\times}10^{-5}$ \\
WSD (warmup / stable / decay) & 5K / 65K / 17.5K & 0.5K / 19K / 0.5K & 0.5K / 19K / 0.5K \\
Optimizer state    & -- & fresh & fresh \\
AdamW $\beta$, weight decay & (0.9, 0.95), 0 & (0.9, 0.95), 0 & (0.9, 0.95), 0 \\
Gradient clipping  & 1.0 & 1.0 & 1.0 \\
EMA decay          & 0.9999 & 0.9995 & 0.9995 \\
Time distribution  & \multicolumn{3}{c}{logit-normal(0, 1), shift $s{=}7$, $\tau \geq 0.05$ in loss} \\
Self-rollout prob.\ / steps & -- & -- & 0.5 / 4 Euler \\
Precision          & \multicolumn{3}{c}{bf16, \texttt{torch.compile}} \\
GPUs (GH200)       & 64 & 128 & 128 \\
\bottomrule
\end{tabular}
\end{adjustbox}
\end{table}

We keep the time shift $s{=}7$ of RAE~\cite{rae}; preliminary experiments with other shifts gave similar generation quality.

\subsection{Training Data}
\label{sec:supp_data}

We use the publicly available part of the Orbis~2 training mix~\cite{orbis2}, excluding the proprietary NATIX subset (\cref{tab:supp_data}). All videos are at 10\,Hz; a training clip of $K{+}C{=}25$ frames starts every 5 frames. The self-rollout stage additionally samples nuPlan and nuScenes training clips with a start every frame, mixed with the main data.

\begin{table}[H]
\centering
\caption{\textbf{Training data.} Hours per source.}
\label{tab:supp_data}
\footnotesize
\begin{tabular}{@{}lcc@{}}
\toprule
Source & Hours & Used in \\
\midrule
BDD100K~\cite{bdd100k}       & 659   & all stages \\
OpenDV~\cite{genad}         & 1{,}124 & all stages \\
PhysicalAI-AV~\cite{physicalai} & 1{,}633 & all stages \\
\midrule
Total                        & 3{,}418 & \\
\midrule
nuPlan (train)               & 79.1  & self-rollout \\
nuScenes (train)             & 3.8   & self-rollout \\
\bottomrule
\end{tabular}
\end{table}

\subsection{HiDi Tokenizer}
\label{sec:supp_tokenizer}

\paragraph{Encoder.} A frozen DINOv2-B with registers~\cite{oquab2024dinov2,darcet2024registers}. Patch tokens of blocks 3, 6, 9 and 12 are each passed through the final LayerNorm without affine parameters and averaged (768 dimensions). Positional embeddings are bicubically interpolated to the input resolution.

\paragraph{Decoder.} A ViT-XL decoder following RAE~\cite{rae}: a linear embedding $768 \to 1152$, fixed sinusoidal positional embeddings, 28 transformer layers (width 1152, 16 heads, MLP width 4096, GELU) and a linear head to $14{\times}14{\times}3$ pixel patches; 415M parameters.

\paragraph{Losses.} L1 + LPIPS (VGG-16, weight 1.0) + adversarial loss with adaptive weight and base weight 0.75. The discriminator uses a frozen DINO ViT-S/8 backbone with five trainable heads on blocks 2, 5, 8, 11 and the output, with spectral normalization and DiffAugment; it is trained with a hinge loss. Gaussian noise with $\sigma \sim \mathcal{U}[0, 0.8]$ is added to the encoder features during training.

\paragraph{Schedule.} AdamW ($\beta = (0.9, 0.95)$, no weight decay), learning rate $2{\times}10^{-4}$ with one warmup epoch and cosine decay to $2{\times}10^{-5}$, batch size 256, EMA decay 0.9978, bf16. At $196{\times}336$ we train for 16 epochs (32.8K steps; adversarial loss from epoch 8, discriminator updates from epoch 6). The $280{\times}518$ decoder is initialized from the $196{\times}336$ EMA weights, with positional embeddings regenerated for the new grid, and fine-tuned for 8 epochs (adversarial loss from epoch 4).

\paragraph{Data.} 524{,}946 frames, a fifth of the tokenizer training data of Orbis~2~\cite{orbis2}, excluding all evaluation clips.

% ==================================================================
\section{Evaluation Details}
\label{sec:supp_eval}

\subsection{Evaluation Sets}

Each clip provides 21 frames before the generation start, followed by 160 ground-truth frames (16\,s at 10\,Hz). The 21 frames cover the longest native context among all models: Orbis~2's high-level predictor conditions on 5 frames at 2\,Hz, i.e.\ 2\,s or 21 frames at 10\,Hz. Every model starts generating at the same frame and uses as many of the preceding frames as its native context requires. Clips are selected deterministically from each set in a fixed order.
\begin{itemize}
\item \textbf{BDD:} BDD100K validation set.
\item \textbf{nuPlan:} the nuPlan validation clips used by Orbis~2.
\item \textbf{nuPlan-turns:} nuPlan validation clips with large heading changes ($127.8^\circ$--$311.1^\circ$ over the clip).
\item \textbf{nuScenes:} nuScenes validation clips (the evaluation list of Epona~\cite{epona}).
\end{itemize}
Clip lists will be released.

\subsection{FVD}

FVD uses the Kinetics-400 I3D network (400-dimensional logits), the checkpoint used by the evaluation code of Orbis~2. Frames are resized anisotropically to $224{\times}224$ (bilinear) and scaled to $[-1, 1]$, and the Fr\'echet distance is computed with the TF-GAN formulation. Generated and reference frames are compared at each model's generation resolution. FVD 6s and FVD 16s use the first 60 and all 160 generated frames (30 and 80 frames for Orbis, which runs at 5\,Hz). The four windows cover frames 0--39, 40--79, 80--119 and 120--159 (20 frames each at 5\,Hz); the slope is (window~4 $-$ window~1)$/3$ \cite{orbis2}. All results use seed 42 and a single run.

\subsection{Baseline Settings}

\cref{tab:supp_baselines} lists the inference settings of all baselines. All generation is unconditional; Epona, whose released configuration expects actions, receives identity poses. Cosmos Predict~2.5 generates at 16\,Hz, and we resample its output to 10\,Hz by linear interpolation. For Orbis~2 we use 30 and 20 sampling steps for its high-level and low-level predictors instead of the faster default, which reproduces its published results.

\begin{table}[h]
\centering
\caption{\textbf{Baseline inference settings.}}
\label{tab:supp_baselines}
\footnotesize
\setlength{\tabcolsep}{3pt}
\begin{adjustbox}{max width=\linewidth}
\begin{tabular}{@{}lccccc@{}}
\toprule
Model & Res. & Gen.\ rate & Ctx. & NFE & CFG \\
\midrule
Vista~\cite{vista}                 & 576$\times$1024 & 10\,Hz & 1  & 50 & 2.5 \\
Epona~\cite{epona}                 & 512$\times$1024 & 10\,Hz & 10 & 100 & -- \\
Cosmos Predict 2.5~\cite{cosmos25} & 704$\times$1280 & 16$\to$10\,Hz & 5 & 35 & 7.0 \\
Cosmos 3 Nano~\cite{cosmos3}       & 720$\times$1280 & 10\,Hz & 1  & 35 & 6.0 \\
Orbis~\cite{orbis}                 & 288$\times$512  & 5\,Hz  & 5  & 30 & -- \\
Orbis 2~\cite{orbis2}              & 288$\times$512  & 10\,Hz & 21 & 30+20 & -- \\
HiDi (ours)                        & 280$\times$518  & 10\,Hz & 5  & 20 & -- \\
\bottomrule
\end{tabular}
\end{adjustbox}
\end{table}

\subsection{Efficiency}

Throughput is measured on a single GH200 after 2 warm-up clips, averaging 10 timed clips, including decoding to pixels. \cref{tab:supp_speed} gives HiDi's timing at both resolutions.

\begin{table}[h]
\centering
\caption{\textbf{HiDi inference time} for a 160-frame (16\,s) rollout, 20 NFE, chunk size 20, single GH200.}
\label{tab:supp_speed}
\footnotesize
\setlength{\tabcolsep}{3pt}
\begin{adjustbox}{max width=\linewidth}
\begin{tabular}{@{}lcccccc@{}}
\toprule
Res. & Batch & 1 NFE & 1 AR step & Rollout & Per video & Real time \\
\midrule
196$\times$336 & 1  & 55.9\,ms  & 1.14\,s & 9.37\,s  & 9.37\,s & 1.7$\times$ \\
196$\times$336 & 4  & 217.4\,ms & 4.36\,s & 36.05\,s & 9.01\,s & 1.8$\times$ \\
196$\times$336 & 16 & 861.2\,ms & 17.28\,s & 142.7\,s & 8.92\,s & 1.8$\times$ \\
280$\times$518 & 1  & 215.4 ms & 4.31 s & 34.5\,s & 34.5\,s & 0.46$\times$ \\
\bottomrule
\end{tabular}
\end{adjustbox}
\end{table}

% ==================================================================
\section{Tokenizer Reconstruction}
\label{sec:supp_recon}

\cref{tab:supp_recon} extends \cref{tab:tokenizers}, on the same 800 clips. Decoding from the last DINOv2 layer alone is far worse than multi-layer aggregation at both resolutions. Compressing the features to 16 dimensions with FAE~\cite{gao2025fae} (LoDi) costs most of the reconstruction quality; fine-tuning the pixel decoder on the reconstructed features recovers part of it, but rFVD remains an order of magnitude above the uncompressed tokenizer.

\begin{table}[h]
\centering
\caption{\textbf{Reconstruction of all tokenizer variants.} MLS: multi-layer aggregation; LL: last layer; FT: pixel decoder fine-tuned on FAE-reconstructed features.}
\label{tab:supp_recon}
\footnotesize
\setlength{\tabcolsep}{2.5pt}
\begin{adjustbox}{max width=\linewidth}
\begin{tabular}{@{}lcccccccc@{}}
\toprule
Encoder & Latent & Res. & rFVD$\downarrow$ & rFID$\downarrow$ & PSNR$\uparrow$ & SSIM$\uparrow$ & LPIPS$\downarrow$ \\
\midrule
MLS (HiDi)        & 768 & 196$\times$336 & 21.15  & 1.15  & 29.59 & 0.883 & 0.070 \\
MLS (HiDi)        & 768 & 280$\times$518 & \textbf{11.59} & \textbf{0.76} & \textbf{32.63} & \textbf{0.927} & \textbf{0.060} \\
LL                & 768 & 196$\times$336 & 300.76 & 4.00  & 20.71 & 0.581 & 0.223 \\
LL                & 768 & 280$\times$518 & 195.46 & 3.19  & 22.58 & 0.665 & 0.203 \\
\midrule
MLS + FAE-16      & 16  & 196$\times$336 & 245.09 & 10.50 & 23.61 & 0.677 & 0.203 \\
MLS + FAE-16, FT (LoDi) & 16 & 196$\times$336 & 175.97 & 2.58 & 23.16 & 0.668 & 0.170 \\
MLS + FAE-16, FT  & 16  & 280$\times$518 & 128.84 & 2.71  & 24.66 & 0.723 & 0.170 \\
LL + FAE-16       & 16  & 196$\times$336 & 393.99 & 5.87  & 19.33 & 0.533 & 0.260 \\
LL + FAE-16, FT   & 16  & 196$\times$336 & 406.31 & 5.23  & 19.35 & 0.536 & 0.258 \\
LL + FAE-16, FT   & 16  & 280$\times$518 & 326.19 & 5.06  & 20.81 & 0.614 & 0.245 \\
\bottomrule
\end{tabular}
\end{adjustbox}
\end{table}

\paragraph{FAE-16 (LoDi).} The compressor follows FAE~\cite{gao2025fae}: a single self-attention layer (24 heads of dimension 256) maps the 768-dimensional features to the mean and log-variance of a 16-dimensional latent, and a feature decoder (linear $16 \to 768$, six transformer blocks with 2D RoPE and SwiGLU) reconstructs them. It is trained with MSE and a KL weight of 0.01 for 200K steps (batch size 1024, AdamW, learning rate $10^{-4}$) on the tokenizer training data. The pixel decoder is then fine-tuned for 4 epochs on FAE-reconstructed features, with additional noise $\sigma \le 0.03$ in the reconstructed feature space. LoDi latents are not standardized.
LoDi's FAE-16 latent also probes poorly (12.5 mIoU, 10.37 RMSE vs.\ 55.0 and 4.12 uncompressed at $196{\times}336$), a property of this compressor rather than of compression in general.

% ==================================================================
\section{Additional Generation Results}
\label{sec:supp_gen}

\subsection{Windowed FVD}

\cref{tab:supp_windows} gives the numbers behind \cref{fig:windowed_fvd}.

\begin{table}[h]
\centering
\caption{\textbf{Windowed FVD$\downarrow$} over four consecutive 4\,s windows and the slope (window~4 $-$ window~1)$/3$. Best in \textbf{bold}, second \underline{underlined} per dataset. A low slope alone does not indicate good long-horizon generation: on nuPlan, Cosmos~3 Nano has the lowest slope (16.4) but a higher FVD than HiDi\,+\,self-rollout in every window (269.7 vs.\ 58.4 in the first, 318.9 vs.\ 137.9 in the last), since it starts from a much worse initial quality.}
\label{tab:supp_windows}
\footnotesize
\setlength{\tabcolsep}{3pt}
\begin{adjustbox}{max width=\linewidth}
\begin{tabular}{@{}lccccc@{}}
\toprule
Model & 0--4\,s & 4--8\,s & 8--12\,s & 12--16\,s & Slope \\
\midrule
\multicolumn{6}{@{}l}{\textit{BDD}} \\
Vista              & 272.9 & 622.3 & 1048.0 & 1395.9 & 374.3 \\
Epona              & 569.4 & 811.1 & 1001.0 & 1178.9 & 203.2 \\
Cosmos 2.5         & 140.6 & 226.1 & 295.7 & 348.5 & 69.3 \\
Cosmos 3 Nano      & 128.9 & 208.5 & 285.5 & 352.8 & 74.6 \\
Orbis              & 109.8 & 211.3 & 370.7 & 534.3 & 141.5 \\
Orbis 2            & \textbf{67.2} & 134.1 & 202.8 & 262.9 & 65.2 \\
HiDi               & \underline{72.1} & \underline{124.0} & \underline{191.1} & \underline{253.3} & \underline{60.4} \\
HiDi\,+\,self-rollout & 73.1 & \textbf{107.1} & \textbf{153.4} & \textbf{201.7} & \textbf{42.9} \\
\midrule
\multicolumn{6}{@{}l}{\textit{nuPlan}} \\
Vista              & 231.2 & 587.2 & 963.3 & 1367.8 & 378.8 \\
Epona              & 273.0 & 488.7 & 661.6 & 825.3 & 184.1 \\
Cosmos 2.5         & 136.4 & 260.1 & 313.5 & 364.0 & 75.9 \\
Cosmos 3 Nano      & 269.7 & 288.6 & 317.8 & 318.9 & \textbf{16.4} \\
Orbis              & 127.6 & 230.4 & 301.3 & 352.9 & 75.1 \\
Orbis 2            & 116 & 160 & 197 & \underline{228} & 37.1 \\
HiDi               & \underline{81.7} & \underline{150.5} & \underline{188.4} & 241.9 & 53.4 \\
HiDi\,+\,self-rollout & \textbf{58.4} & \textbf{107.1} & \textbf{117.8} & \textbf{137.9} & \underline{26.5} \\
\midrule
\multicolumn{6}{@{}l}{\textit{nuPlan-turns}} \\
Vista              & 158.9 & 553.9 & 997.0 & 1401.6 & 414.2 \\
Epona              & 235.1 & 480.5 & 685.6 & 952.3 & 239.1 \\
Cosmos 2.5         & 214.7 & 502.1 & 659.9 & 732.8 & 172.7 \\
Cosmos 3 Nano      & 486.0 & 532.4 & 591.9 & 654.2 & \underline{56.1} \\
Orbis              & 145.7 & 313.2 & 383.7 & 465.3 & 106.5 \\
Orbis 2            & 126 & \underline{201} & \underline{271} & \underline{313} & 62.3 \\
HiDi               & \underline{109.8} & 219.8 & 278.5 & 353.5 & 81.2 \\
HiDi\,+\,self-rollout & \textbf{58.0} & \textbf{113.2} & \textbf{158.1} & \textbf{201.9} & \textbf{48.0} \\
\midrule
\multicolumn{6}{@{}l}{\textit{nuScenes}} \\
Vista              & 270.8 & 710.9 & 1124.4 & 1491.4 & 406.9 \\
Epona              & 273.6 & 452.2 & 576.6 & 781.7 & 169.4 \\
Cosmos 2.5         & 190.9 & 377.2 & 445.5 & 496.2 & 101.8 \\
Cosmos 3 Nano      & 425.0 & 490.8 & 484.6 & 546.4 & \textbf{40.5} \\
Orbis              & 150.0 & 293.4 & 374.4 & 457.6 & 102.6 \\
Orbis 2            & \textbf{124} & \underline{224} & \underline{266} & 319 & 65.0 \\
HiDi               & 136.0 & 234.9 & 268.6 & \underline{314.2} & 59.4 \\
HiDi\,+\,self-rollout & \underline{126} & \textbf{210} & \textbf{253} & \textbf{294} & \underline{56.0} \\
\bottomrule
\end{tabular}
\end{adjustbox}
\end{table}

\subsection{Per-Dataset Ablations}

\cref{tab:supp_chunk} gives the per-dataset results of the chunk-size and context ablations of \cref{sec:rollout}, and \cref{tab:supp_lodi} those of LoDi. All models are trained at $196{\times}336$ with the pretraining schedule of HiDi and rolled out with $S{=}C$.

\begin{table*}[t]
\centering
\caption{\textbf{Prediction target and context ablations} per evaluation set (FVD$\downarrow$ at 6\,s and 16\,s, and slope). Time-shifted: the single-frame target of RAE-NWM~\cite{raenwm}.}
\label{tab:supp_chunk}
\footnotesize
\setlength{\tabcolsep}{3.5pt}
\begin{tabular}{@{}llcccccccccccc@{}}
\toprule
& & \multicolumn{3}{c}{BDD} & \multicolumn{3}{c}{nuPlan} & \multicolumn{3}{c}{nuPlan-turns} & \multicolumn{3}{c}{nuScenes} \\
\cmidrule(lr){3-5} \cmidrule(lr){6-8} \cmidrule(lr){9-11} \cmidrule(l){12-14}
Target & $K$ & 6s & 16s & Slope & 6s & 16s & Slope & 6s & 16s & Slope & 6s & 16s & Slope \\
\midrule
Next frame   & 5  & 566.8 & 1315.5 & 1231.7 & 533.5 & 985.0 & 1044.5 & 828.9 & 1187.0 & 966.1 & 982.4 & 1411.2 & 1075.2 \\
Time-shifted & 5  & 600.7 & 1117.2 & 1326.1 & 648.5 & 920.4 & 959.7 & 978.2 & 1111.6 & 879.7 & 1159.2 & 1264.5 & 827.5 \\
$C{=}5$      & 5  & 116.4 & 307.7 & 284.6 & 151.3 & 303.5 & 217.0 & 151.2 & 317.8 & 270.4 & 232.4 & 401.9 & 236.1 \\
$C{=}10$     & 5  & 85.4 & 182.9 & 145.1 & 107.9 & 180.4 & 100.1 & 142.7 & 201.7 & 113.4 & 179.5 & 239.7 & 109.5 \\
$C{=}20$     & 5  & 63.0 & 101.0 & 72.7 & 77.4 & 117.1 & 55.0 & 107.4 & 162.5 & 80.3 & 128.1 & 164.0 & 75.9 \\
$C{=}30$     & 5  & 62.8 & 93.9 & 57.1 & 84.3 & 112.0 & 39.9 & 123.3 & 188.1 & 80.5 & 145.3 & 180.1 & 70.6 \\
\midrule
$C{=}20$     & 10 & 61.5 & 107.7 & 83.2 & 80.0 & 122.7 & 61.2 & 112.3 & 153.1 & 74.5 & 130.7 & 170.6 & 78.6 \\
\bottomrule
\end{tabular}
\end{table*}

\begin{table*}[t]
\centering
\caption{\textbf{HiDi vs.\ LoDi} per evaluation set (FVD$\downarrow$ at 6\,s and 16\,s, and slope), $196{\times}336$, $S{=}C$.}
\label{tab:supp_lodi}
\footnotesize
\setlength{\tabcolsep}{3.5pt}
\begin{tabular}{@{}llcccccccccccc@{}}
\toprule
& & \multicolumn{3}{c}{BDD} & \multicolumn{3}{c}{nuPlan} & \multicolumn{3}{c}{nuPlan-turns} & \multicolumn{3}{c}{nuScenes} \\
\cmidrule(lr){3-5} \cmidrule(lr){6-8} \cmidrule(lr){9-11} \cmidrule(l){12-14}
Latent & $C$ & 6s & 16s & Slope & 6s & 16s & Slope & 6s & 16s & Slope & 6s & 16s & Slope \\
\midrule
HiDi (768-d) & 5  & 116.4 & 307.7 & 284.6 & 151.3 & 303.5 & 217.0 & 151.2 & 317.8 & 270.4 & 232.4 & 401.9 & 236.1 \\
             & 20 & 63.0 & 101.0 & 72.7 & 77.4 & 117.1 & 55.0 & 107.4 & 162.5 & 80.3 & 128.1 & 164.0 & 75.9 \\
\midrule
LoDi (16-d)  & 5  & 258.4 & 735.8 & 655.5 & 293.3 & 710.3 & 598.6 & 370.7 & 886.4 & 683.8 & 486.5 & 1096.8 & 780.1 \\
             & 20 & 158.2 & 308.6 & 212.5 & 169.5 & 305.0 & 205.4 & 245.0 & 432.5 & 265.7 & 301.5 & 487.9 & 261.6 \\
\bottomrule
\end{tabular}
\end{table*}

\paragraph{Prediction parameterization.} \cref{tab:supp_vpred} compares clean-chunk ($x$) and velocity ($v$) prediction. These runs use an earlier training setup (100K steps, linear schedule) and are therefore not directly comparable to \cref{tab:supp_chunk}; the two parameterizations are within a few points at 16s.

\begin{table}[h]
\centering
\caption{\textbf{$x$- vs.\ $v$-prediction} (FVD$\downarrow$ at 6\,s / 16\,s; earlier training setup).}
\label{tab:supp_vpred}
\footnotesize
\setlength{\tabcolsep}{3pt}
\begin{adjustbox}{max width=\linewidth}
\begin{tabular}{@{}lcccc@{}}
\toprule
Target & BDD & nuPlan & nuPlan-turns & nuScenes \\
\midrule
$x$ & 61.5 / 98.9 & 78.6 / 117.1 & 118.3 / 171.9 & 131.3 / 169.0 \\
$v$ & 61.6 / 95.5 & 85.2 / 123.8 & 112.2 / 164.8 & 135.9 / 173.1 \\
\bottomrule
\end{tabular}
\end{adjustbox}
\end{table}

\subsection{Rollout Stride}

\cref{tab:supp_stride} gives the full numbers of the stride experiment of \cref{sec:rollout} on BDD. The weights of the $C{=}20$ model are fixed; only the number of frames committed per step changes.

\begin{table}[h]
\centering
\caption{\textbf{Rollout stride} with fixed $C{=}20$ weights on BDD (FVD$\downarrow$). The natively trained $C{=}5$ model is shown for reference.}
\label{tab:supp_stride}
\footnotesize
\setlength{\tabcolsep}{4pt}
\begin{tabular}{@{}lccccc@{}}
\toprule
Model & $S$ & AR steps & 3\,s & 6\,s & 16\,s \\
\midrule
$C{=}20$ & 20 & 8  & 65.9 & 63.0 & 101.0 \\
$C{=}20$ & 15 & 11 & 65.1 & 67.5 & 117.6 \\
$C{=}20$ & 10 & 16 & 76.2 & 85.1 & 163.7 \\
$C{=}20$ & 5  & 32 & 100.0 & 128.2 & 293.0 \\
\midrule
$C{=}5$  & 5  & 32 & 85.3 & 116.4 & 307.7 \\
\bottomrule
\end{tabular}
\end{table}

\subsection{Self-Rollout and Additional Data}

The self-rollout stage also uses nuPlan and nuScenes training data (\cref{sec:exp_training}). To separate the two effects, we fine-tune the $280{\times}518$ model with and without self-rollout, on the pretraining data alone and with the added nuPlan and nuScenes data (\cref{tab:supp_sr}). In this controlled setting, the added sources are sampled equally often as the main data; the model in \cref{tab:main} instead adds them without rebalancing.

\paragraph{Self-rollout alone.} On the pretraining data, self-rollout strongly improves BDD, the largest source of that data (FVD at 16\,s from 93.5 to 75.7, slope from 60.4 to 39.1), but degrades nuPlan-turns and nuScenes (168.1 to 179.2 and 169.0 to 177.7). The model adapts to its own rollouts on the dominant domain at the expense of others, which motivates adding nuPlan and nuScenes data.

\paragraph{Data alone.} Without self-rollout, the added data mainly improves the nuPlan sets at short horizons (FVD at 6\,s from 78.9 to 58.2 on nuPlan and from 112.5 to 53.2 on nuPlan-turns), while FVD at 16\,s on BDD and nuScenes is nearly unchanged.

\paragraph{Both.} At equal data, self-rollout improves FVD at 16\,s on every set (by 21\% on BDD, 12\% on nuPlan, 13\% on nuPlan-turns and 6\% on nuScenes) and reduces the slope by 25--39\%. The two are complementary. The data improves the starting quality on the domains it covers, and self-rollout slows the degradation over the rollout.

\begin{table*}[t]
\centering
\caption{\textbf{Separating self-rollout from additional data} ($280{\times}518$; FVD$\downarrow$ at 6\,s and 16\,s, and slope). ``+ data'': nuPlan and nuScenes training data, sampled equally often as the main data. The last row is the model of \cref{tab:main}, which adds the same data without rebalancing.}
\label{tab:supp_sr}
\footnotesize
\setlength{\tabcolsep}{3.5pt}
\begin{tabular}{@{}lcccccccccccc@{}}
\toprule
& \multicolumn{3}{c}{BDD} & \multicolumn{3}{c}{nuPlan} & \multicolumn{3}{c}{nuPlan-turns} & \multicolumn{3}{c}{nuScenes} \\
\cmidrule(lr){2-4} \cmidrule(lr){5-7} \cmidrule(lr){8-10} \cmidrule(l){11-13}
Model & 6s & 16s & Slope & 6s & 16s & Slope & 6s & 16s & Slope & 6s & 16s & Slope \\
\midrule
HiDi                    & 63.8 & 93.5 & 60.4 & 78.9 & 118.6 & 53.4 & 112.5 & 168.1 & 81.2 & 142.7 & 169.0 & 59.4 \\
+ self-rollout          & 61.6 & 75.7 & 39.1 & 82.9 & 111.5 & 41.4 & 115.5 & 179.2 & 74.7 & 151.8 & 177.7 & 59.8 \\
+ data                  & 67.6 & 93.6 & 59.2 & 58.2 & 88.1 & 45.2 & 53.2 & 95.9 & 68.1 & 135.6 & 167.6 & 50.4 \\
+ data + self-rollout   & 59.5 & 74.3 & 44.4 & 55.3 & 77.6 & 31.3 & 56.0 & 83.0 & 41.4 & 141.0 & 158.2 & 35.1 \\
\midrule
\textcolor{gray}{+ data + self-rollout (\cref{tab:main})} & \textcolor{gray}{59.0} & \textcolor{gray}{74.1} & \textcolor{gray}{42.9} & \textcolor{gray}{56.9} & \textcolor{gray}{77.0} & \textcolor{gray}{26.5} & \textcolor{gray}{55.2} & \textcolor{gray}{91.6} & \textcolor{gray}{48.0} & \textcolor{gray}{128.4} & \textcolor{gray}{149.5} & \textcolor{gray}{56.0} \\
\bottomrule
\end{tabular}
\end{table*}

% ==================================================================
\section{Representation Probing}
\label{sec:supp_probe}

\subsection{Protocol}

\paragraph{Feature extraction.} A single image is encoded with the HiDi Tokenizer encoder at $280{\times}518$ and tiled into all $K{=}5$ context slots and all $C{=}20$ target slots; the target slots are noised with flow time $\tau{=}0.02$. We run the frozen predictor (EMA weights) and take the hidden state of the first target slot at the probed block ($20{\times}37{\times}1152$). Encoder baselines use the encoder output directly ($20{\times}37{\times}768$).

\paragraph{Heads.} Segmentation: batch normalization and a $1{\times}1$ convolution to the 19 Cityscapes classes, bilinearly upsampled to the label resolution, cross-entropy loss. Depth: batch normalization, $4\times$ bilinear upsampling and a $1{\times}1$ convolution to 256 bins linearly spaced over $[0, 80]$\,m, trained with cross-entropy on the discretized depth and decoded as the softmax-weighted bin center, on the KITTI Eigen split (22{,}285 training and 873 test images, no Garg crop).

\paragraph{Optimization.} AdamW (learning rate $3{\times}10^{-4}$, weight decay $10^{-4}$), cosine schedule, 50 epochs, batch size 8, no augmentation; we report the final epoch. The learning rate was selected from $\{3{\times}10^{-5}, 10^{-4}, 3{\times}10^{-4}\}$ on the HiDi predictor (58.6, 60.7 and 61.6 mIoU). Batch normalization before the linear layer stabilizes training on features with large per-channel variance; the probe remains linear.

\subsection{Per-Class Segmentation}

\cref{tab:supp_perclass} breaks down the segmentation probes of \cref{tab:probe_internal} by class.

\begin{table}[h]
\centering
\caption{\textbf{Per-class semantic segmentation probing} (IoU, \%) on Cityscapes. DINOv2-B and Orbis~2 numbers from~\cite{orbis2}. HiDi at $280{\times}518$, block 24. In parentheses: difference to the corresponding Orbis~2 column (encoder vs.\ tokenizer, predictor vs.\ predictor).}
\label{tab:supp_perclass}
\footnotesize
\setlength{\tabcolsep}{3pt}
\resizebox{\linewidth}{!}{%
\begin{tabular}{@{}lccccc@{}}
\toprule
& & \multicolumn{2}{c}{Orbis 2} & \multicolumn{2}{c}{HiDi (ours)} \\
\cmidrule(lr){3-4} \cmidrule(l){5-6}
Class & DINOv2-B & Tokenizer & Predictor & Encoder & Predictor \\
\midrule
Road & 94.9 & 95.3 & 95.9 & 95.2\,{\scriptsize\textcolor{red!70!black}{($-$0.1)}} & 95.5\,{\scriptsize\textcolor{red!70!black}{($-$0.4)}} \\
Sidewalk & 66.6 & 67.6 & 71.0 & 67.7\,{\scriptsize\textcolor{green!50!black}{(+0.1)}} & 68.4\,{\scriptsize\textcolor{red!70!black}{($-$2.6)}} \\
Building & 83.0 & 84.4 & 84.8 & 85.0\,{\scriptsize\textcolor{green!50!black}{(+0.6)}} & 85.4\,{\scriptsize\textcolor{green!50!black}{(+0.6)}} \\
Wall & 48.3 & 47.7 & 47.9 & 47.2\,{\scriptsize\textcolor{red!70!black}{($-$0.5)}} & 47.7\,{\scriptsize\textcolor{red!70!black}{($-$0.2)}} \\
Fence & 45.8 & 44.8 & 44.9 & 47.4\,{\scriptsize\textcolor{green!50!black}{(+2.6)}} & 46.9\,{\scriptsize\textcolor{green!50!black}{(+2.0)}} \\
Pole & 17.5 & 16.7 & 18.5 & 19.0\,{\scriptsize\textcolor{green!50!black}{(+2.3)}} & 19.5\,{\scriptsize\textcolor{green!50!black}{(+1.0)}} \\
Traffic light & 34.0 & 30.1 & 31.5 & 35.6\,{\scriptsize\textcolor{green!50!black}{(+5.5)}} & 36.1\,{\scriptsize\textcolor{green!50!black}{(+4.6)}} \\
Traffic sign & 42.9 & 41.4 & 43.6 & 44.2\,{\scriptsize\textcolor{green!50!black}{(+2.8)}} & 44.8\,{\scriptsize\textcolor{green!50!black}{(+1.2)}} \\
Vegetation & 80.9 & 83.3 & 83.6 & 84.5\,{\scriptsize\textcolor{green!50!black}{(+1.2)}} & 84.9\,{\scriptsize\textcolor{green!50!black}{(+1.3)}} \\
Terrain & 53.1 & 53.5 & 53.4 & 54.1\,{\scriptsize\textcolor{green!50!black}{(+0.6)}} & 53.2\,{\scriptsize\textcolor{red!70!black}{($-$0.2)}} \\
Sky & 82.1 & 86.6 & 87.0 & 87.3\,{\scriptsize\textcolor{green!50!black}{(+0.7)}} & 87.8\,{\scriptsize\textcolor{green!50!black}{(+0.8)}} \\
Person & 54.2 & 53.0 & 52.7 & 57.0\,{\scriptsize\textcolor{green!50!black}{(+4.0)}} & 57.6\,{\scriptsize\textcolor{green!50!black}{(+4.9)}} \\
Rider & 34.0 & 28.1 & 28.2 & 37.6\,{\scriptsize\textcolor{green!50!black}{(+9.5)}} & 37.0\,{\scriptsize\textcolor{green!50!black}{(+8.8)}} \\
Car & 84.3 & 85.0 & 86.4 & 86.0\,{\scriptsize\textcolor{green!50!black}{(+1.0)}} & 86.5\,{\scriptsize\textcolor{green!50!black}{(+0.1)}} \\
Truck & 70.3 & 67.0 & 67.1 & 71.2\,{\scriptsize\textcolor{green!50!black}{(+4.2)}} & 69.9\,{\scriptsize\textcolor{green!50!black}{(+2.8)}} \\
Bus & 77.8 & 63.4 & 69.5 & 78.0\,{\scriptsize\textcolor{green!50!black}{(+14.6)}} & 76.7\,{\scriptsize\textcolor{green!50!black}{(+7.2)}} \\
Train & 70.6 & 48.5 & 50.0 & 69.5\,{\scriptsize\textcolor{green!50!black}{(+21.0)}} & 69.4\,{\scriptsize\textcolor{green!50!black}{(+19.4)}} \\
Motorcycle & 45.5 & 37.4 & 38.1 & 45.7\,{\scriptsize\textcolor{green!50!black}{(+8.3)}} & 46.6\,{\scriptsize\textcolor{green!50!black}{(+8.5)}} \\
Bicycle & 54.6 & 52.9 & 53.1 & 57.2\,{\scriptsize\textcolor{green!50!black}{(+4.3)}} & 57.4\,{\scriptsize\textcolor{green!50!black}{(+4.3)}} \\
\midrule
mIoU & 60.0 & 57.2 & 58.3 & 61.6\,{\scriptsize\textcolor{green!50!black}{(+4.4)}} & 61.6\,{\scriptsize\textcolor{green!50!black}{(+3.3)}} \\
\bottomrule
\end{tabular}%
}
\end{table}

%==================================================================

\subsection{Probing Across Blocks}
\label{sec:supp_blocks}

\begin{figure}[t]
\centering
\includegraphics[width=\linewidth]{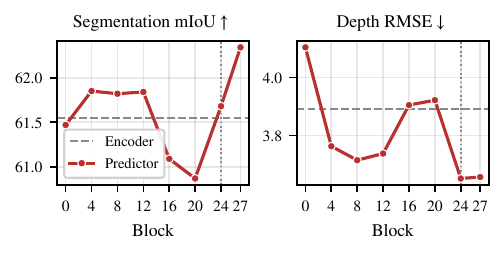}
\caption{\textbf{Probing across predictor blocks.} Linear-probe segmentation mIoU on Cityscapes (left) and depth RMSE on KITTI (right) for each block of the HiDi predictor at $280{\times}518$. Dashed: the encoder (multi-layer DINOv2-B); dotted: block 24, reported in the main paper.}
\label{fig:supp_blocks}
\end{figure}

The main paper probes block 24, the fourth block from the end, following Orbis~2. \cref{fig:supp_blocks} and \cref{tab:supp_blocks_full} show how probe quality varies across all blocks of the predictor, using the same protocol as above.

Probe quality varies non-monotonically with depth. Early blocks (4--12) already match or exceed the encoder on both tasks; intermediate blocks (16--20) fall slightly below it; and the last blocks are the strongest, with block 27 reaching the best segmentation (62.3 mIoU) and block 24 the best depth (3.65 RMSE). Block 24 is thus close to the best value for both tasks, and no block falls far below the encoder: the predictor preserves the encoder's representation throughout, rather than only at its output.

\begin{table}[h]
\centering
\caption{\textbf{Probing across predictor blocks} (HiDi, $280{\times}518$). Segmentation on Cityscapes, depth on KITTI.}
\label{tab:supp_blocks_full}
\footnotesize
\setlength{\tabcolsep}{5pt}
\begin{tabular}{@{}lcccc@{}}
\toprule
Features & mIoU$\uparrow$ & AbsRel$\downarrow$ & RMSE$\downarrow$ & $\delta_1\uparrow$ \\
\midrule
\textcolor{gray}{Encoder} & \textcolor{gray}{61.55} & \textcolor{gray}{0.108} & \textcolor{gray}{3.890} & \textcolor{gray}{87.2} \\
\midrule
Block 0  & 61.47 & 0.117 & 4.104 & 85.6 \\
Block 4  & 61.85 & 0.101 & 3.763 & 88.8 \\
Block 8  & 61.82 & 0.099 & 3.715 & 89.3 \\
Block 12 & 61.84 & 0.101 & 3.738 & 89.0 \\
Block 16 & 61.09 & 0.108 & 3.905 & 87.5 \\
Block 20 & 60.87 & 0.110 & 3.922 & 87.4 \\
Block 24 & 61.68 & \textbf{0.099} & \textbf{3.652} & \textbf{89.7} \\
Block 27 & \textbf{62.34} & \textbf{0.099} & 3.657 & 89.6 \\
\bottomrule
\end{tabular}
\end{table}

\subsection{Readout Heads for Figure~1}
\label{sec:supp_readout}

The segmentation and depth maps in \cref{fig:teaser} are read out directly from HiDi's \emph{predicted} latents, i.e.\ the model's output in the 768-dimensional feature space of the encoder, not from the predictor's internal features used in \cref{sec:supp_probe}. Predicted latents are generated by iterative denoising and deviate slightly from encoder features of real frames, so heads trained only on clean features degrade when applied to them. For visualization we therefore train readout heads on a mix of clean and predicted latents. These heads are used only for visualization.

\paragraph{Heads.} Both heads are linear and follow the probes above, applied to $20{\times}37{\times}768$ latents: batch normalization and a $1{\times}1$ convolution to 19 Cityscapes classes for segmentation, and batch normalization, $4\times$ bilinear upsampling and a $1{\times}1$ convolution to 256 depth bins over $[0, 80]$\,m for depth, decoded as the expected bin center.

\paragraph{Data.} We sample 2{,}000 windows from driving sequences (1{,}800 for training, 200 for validation), each with 5 context frames at 10\,Hz and the frames 0.5\,s and 1.0\,s ahead. Labels are pseudo-labels on the real frames from Mask2Former~\cite{mask2former} (Swin-L, Cityscapes) for segmentation and Depth Anything~V2~\cite{depthanythingv2} (Metric Outdoor, Large) for depth. Each window yields five training samples, all labeled with the pseudo-labels of the corresponding real frame: the encoder latents of the real frames at 0, 0.5 and 1.0\,s, and HiDi's predicted latents at 0.5 and 1.0\,s, obtained by rolling out HiDi from the 5 context frames with the sampling settings of the main paper. This gives 9{,}000 training and 1{,}000 validation samples.

\paragraph{Training.} The heads are trained as the probes of \cref{sec:supp_probe}.

\begin{figure}[t]
\centering
\includegraphics[width=\linewidth]{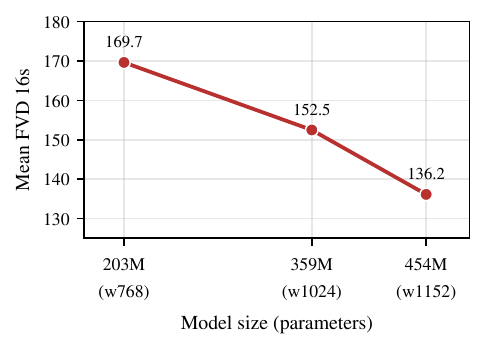}
\caption{\textbf{Model scaling.} Mean FVD 16s$\downarrow$ over the four evaluation sets versus predictor size. All models: 28 blocks, $196{\times}336$, identical data and schedule.}
\label{fig:supp_scaling}
\end{figure}

\section{Model Scaling}
\label{sec:supp_scaling}

To test how HiDi scales with model size, we train predictors of width 768, 1024 and 1152 with the same depth (28 blocks), data and schedule as HiDi at $196{\times}336$: one epoch (87.5K steps, batch size 256), $K{=}5$, $C{=}20$, $S{=}C$. Only the width and number of heads change. FVD improves monotonically with size on all four sets and at both horizons (\cref{fig:supp_scaling}): from 203M to 454M parameters, the mean FVD drops from 129.8 to 94.0 at 6\,s and from 169.7 to 136.2 at 16\,s.

\begin{table*}[H]
\centering
\caption{\textbf{Model scaling} (FVD$\downarrow$ at 6\,s and 16\,s, and slope). All models: 28 blocks, $196{\times}336$, identical data and schedule; only width and heads differ. The last model is HiDi at $196{\times}336$ before high-resolution fine-tuning.}
\label{tab:supp_scaling}
\footnotesize
\setlength{\tabcolsep}{3pt}
\begin{tabular}{@{}lccccccccccccccc@{}}
\toprule
& & & \multicolumn{3}{c}{BDD} & \multicolumn{3}{c}{nuPlan} & \multicolumn{3}{c}{nuPlan-turns} & \multicolumn{3}{c}{nuScenes} & Mean \\
\cmidrule(lr){4-6} \cmidrule(lr){7-9} \cmidrule(lr){10-12} \cmidrule(lr){13-15} \cmidrule(l){16-16}
Width & Heads & Params & 6s & 16s & Slope & 6s & 16s & Slope & 6s & 16s & Slope & 6s & 16s & Slope & 16s \\
\midrule
768  & 12 & 203M & 80.4 & 118.6 & 74.2 & 98.7 & 133.3 & 48.2 & 165.0 & 215.5 & 76.3 & 175.2 & 211.2 & 70.5 & 169.7 \\
1024 & 16 & 359M & 68.2 & 105.9 & 65.5 & 90.9 & 130.8 & 56.1 & 133.6 & 188.6 & 74.2 & 145.0 & 184.7 & 76.2 & 152.5 \\
1152 & 16 & 454M & \textbf{63.0} & \textbf{101.0} & 72.7 & \textbf{77.4} & \textbf{117.1} & 55.0 & \textbf{107.4} & \textbf{162.5} & 80.3 & \textbf{128.1} & \textbf{164.0} & 75.9 & \textbf{136.2} \\
\bottomrule
\end{tabular}
\end{table*}

\section{Qualitative Results}
\label{sec:supp_qual}

\begin{figure*}[p]
\centering
\includegraphics[width=0.95\textwidth]{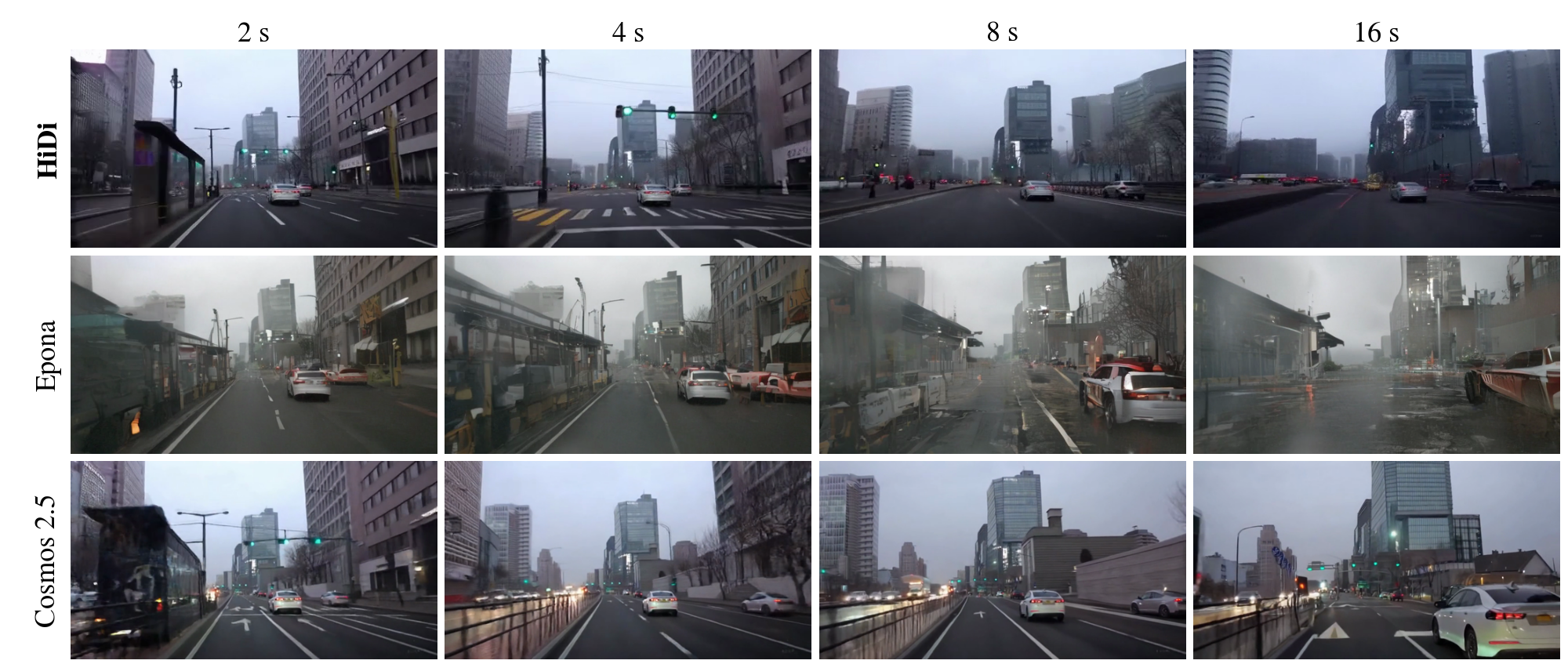}
\caption{\textbf{HiDi\,+\,self-rollout vs.\ Epona and Cosmos~2.5.} Epona fails, while Cosmos~2.5 slows down at the green light.}
\label{fig:supp_qual1}
\vspace{6pt}
\includegraphics[width=0.95\textwidth]{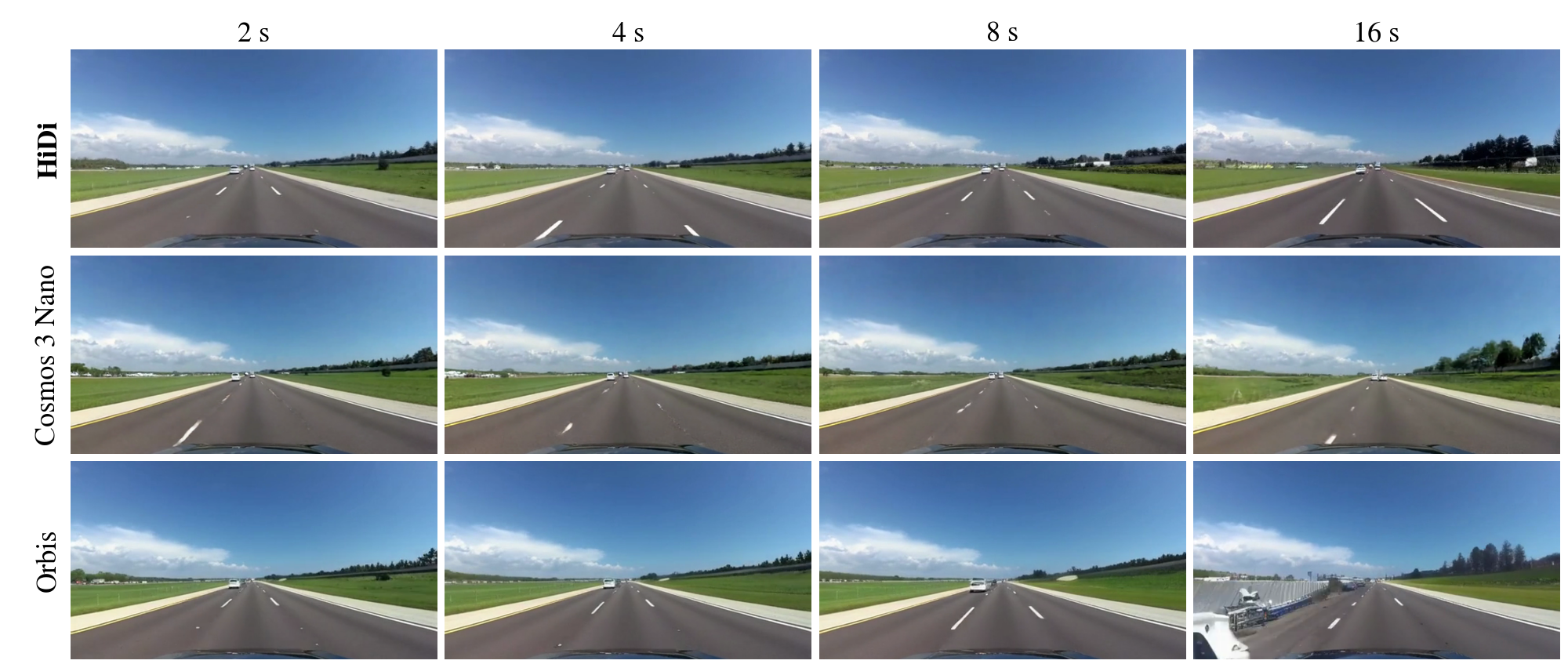}
\caption{\textbf{HiDi\,+\,self-rollout vs.\ Cosmos~3 Nano and Orbis.} Orbis degrades towards the end, while Cosmos~3 Nano produces inconsistent traffic lanes.}
\label{fig:supp_qual2}
\vspace{6pt}
\includegraphics[width=0.95\textwidth]{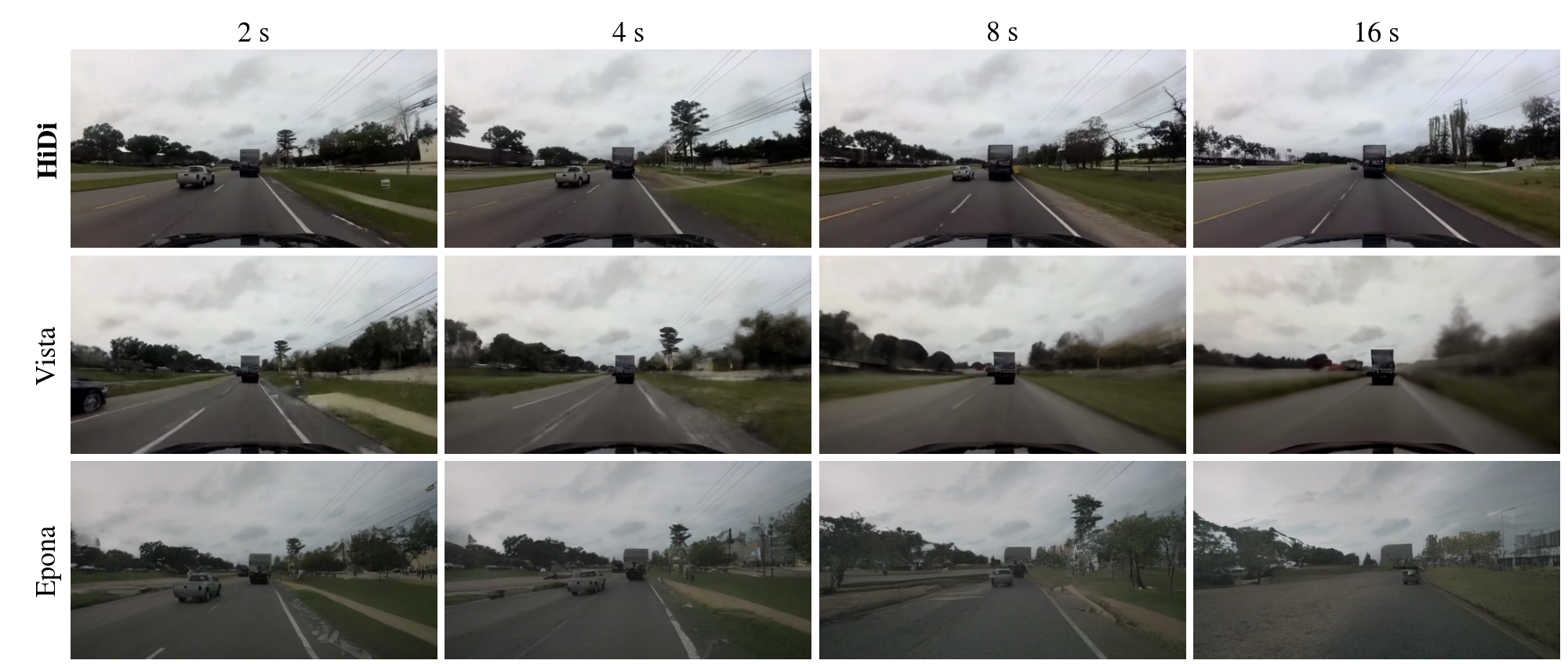}
\caption{\textbf{HiDi\,+\,self-rollout vs.\ Vista and Epona.} Both Vista and Epona degrade quickly.}
\label{fig:supp_qual3}
\end{figure*}

\begin{figure*}[p]
\centering
\includegraphics[width=0.95\textwidth]{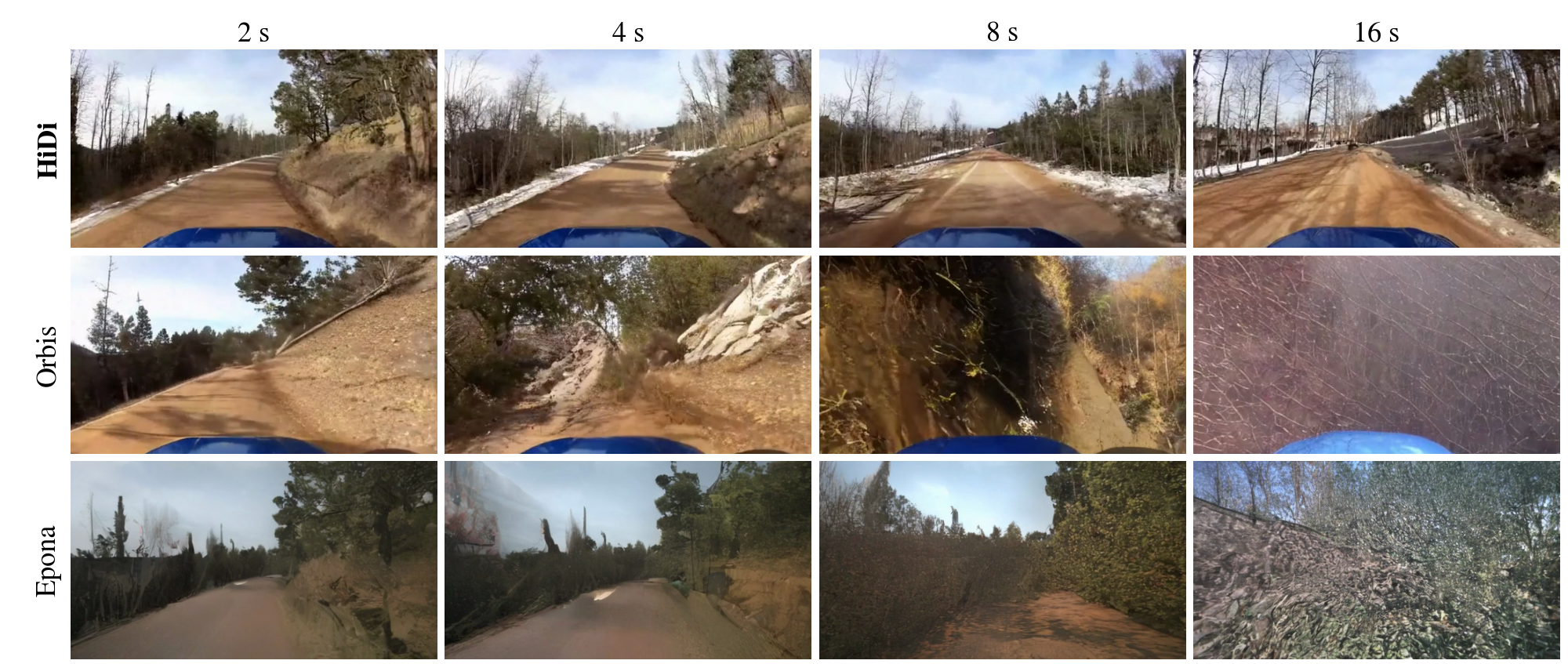}
\caption{\textbf{HiDi\,+\,self-rollout vs.\ Orbis and Epona.} In an off-road scene, Orbis and Epona fail to generate realistic rollouts.}
\label{fig:supp_qual4}
\vspace{6pt}
\includegraphics[width=0.95\textwidth]{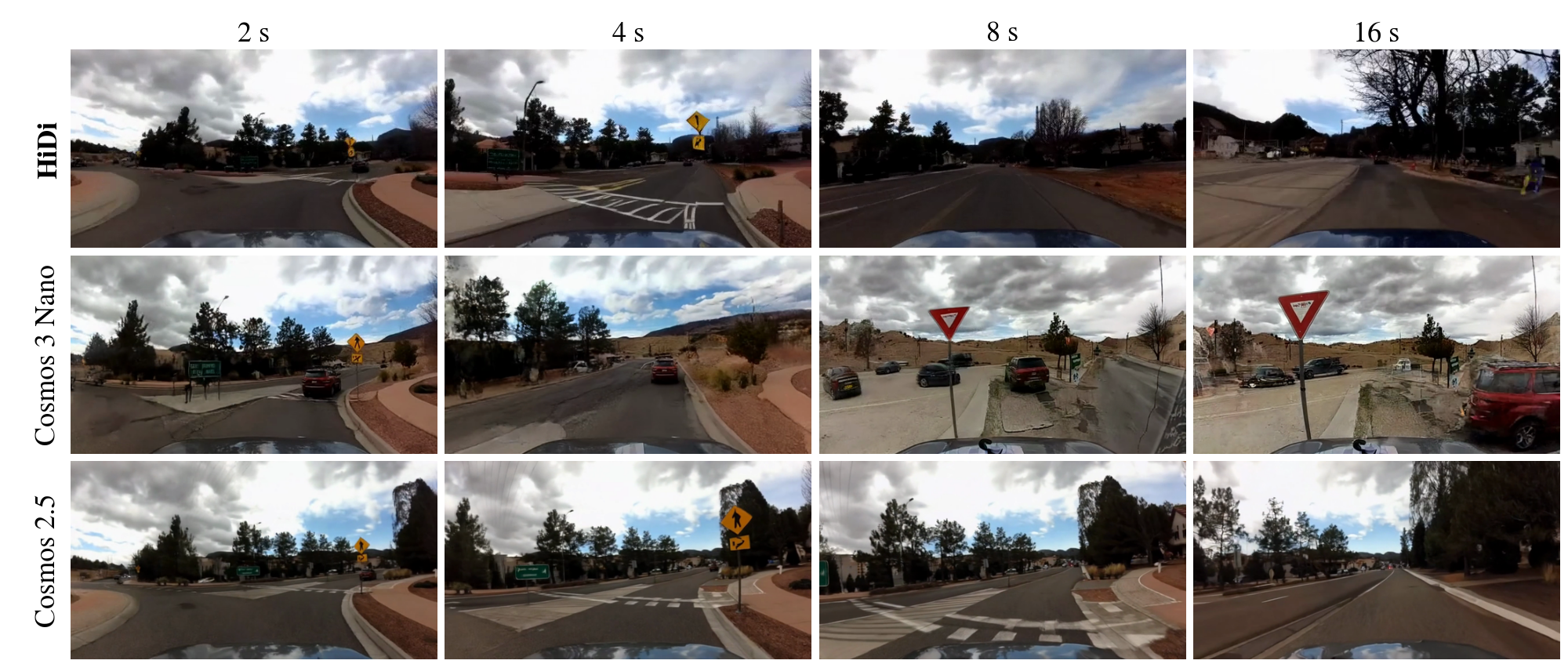}
\caption{\textbf{HiDi\,+\,self-rollout vs.\ Cosmos~3 Nano and Cosmos~2.5.} In a turning scene, Cosmos~3 Nano fails after a few seconds.}
\label{fig:supp_qual5}
\vspace{6pt}
\includegraphics[width=0.95\textwidth]{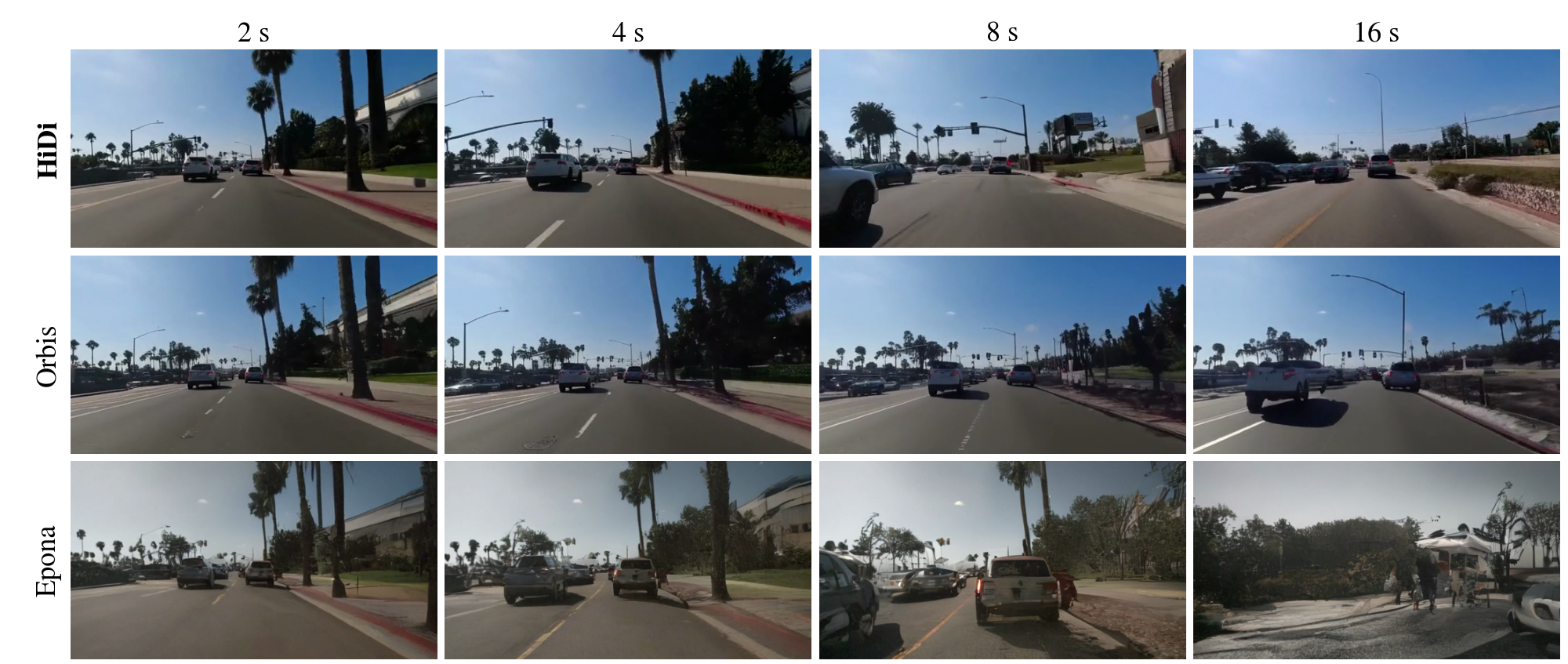}
\caption{\textbf{HiDi\,+\,self-rollout vs.\ Orbis and Epona.} Orbis freezes and object shapes smear, while Epona fails quickly.}
\label{fig:supp_qual6}
\end{figure*}

\begin{figure*}[p]
\centering
\includegraphics[width=0.95\textwidth]{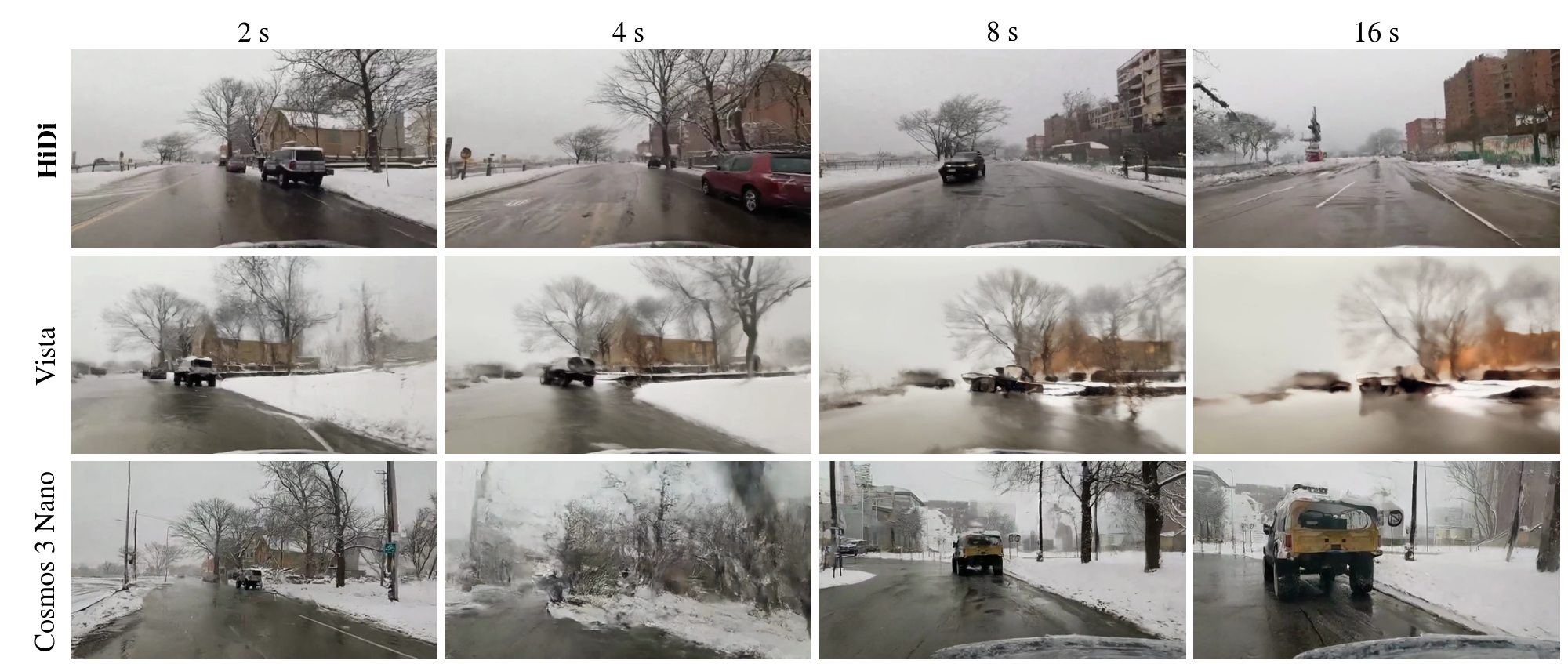}
\caption{\textbf{HiDi\,+\,self-rollout vs.\ Vista and Cosmos~3 Nano.} In a turning scene, both Vista and Cosmos~3 Nano fail to generate realistic rollouts.}
\label{fig:supp_qual7}
\vspace{6pt}
\includegraphics[width=0.95\textwidth]{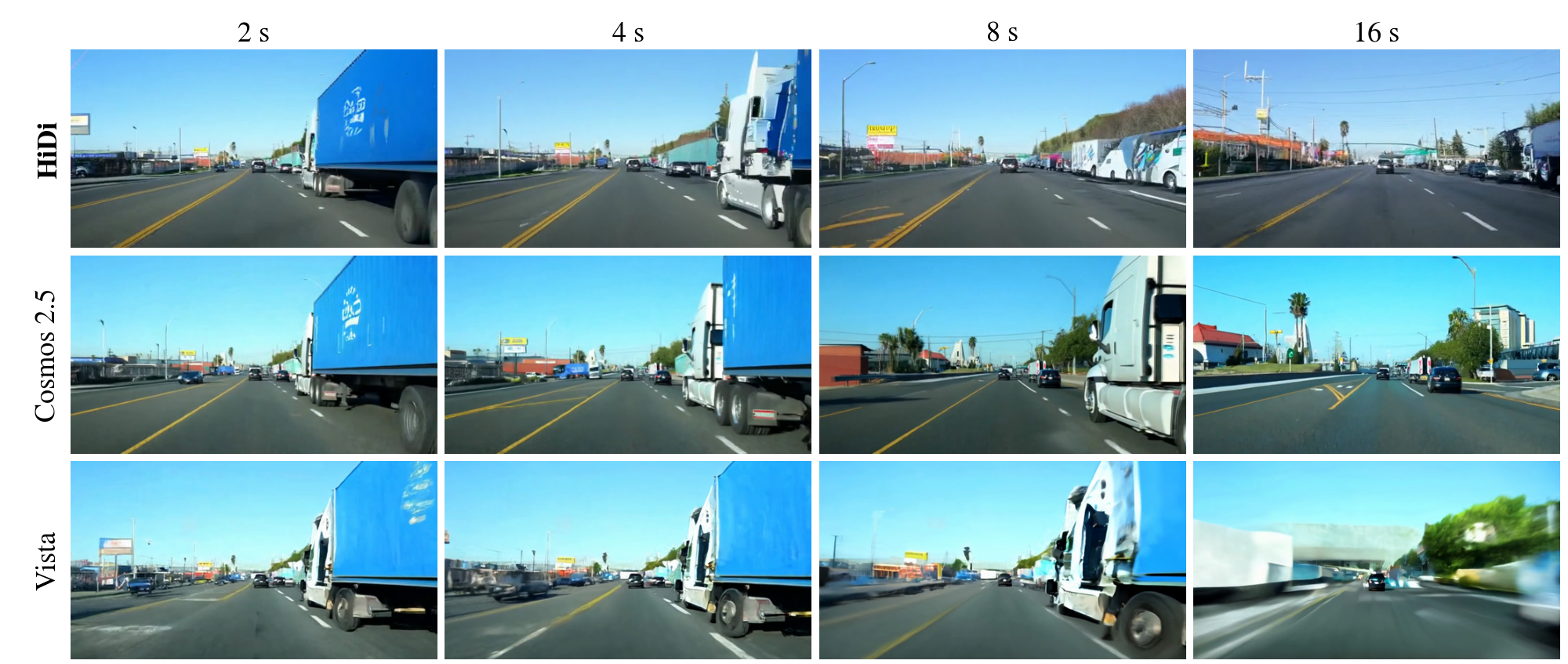}
\caption{\textbf{HiDi\,+\,self-rollout vs.\ Cosmos~2.5 and Vista.} Vista fails on this scene, and Cosmos~2.5 slows the scene down.}
\label{fig:supp_qual8}
\end{figure*}

\cref{fig:supp_qual1,fig:supp_qual2,fig:supp_qual3,fig:supp_qual4,fig:supp_qual5,fig:supp_qual6,fig:supp_qual7,fig:supp_qual8} show additional 16\,s rollouts from the same initial context, with frames at 0, 4, 8, 12 and 16\,s. Each comparison shows HiDi\,+\,self-rollout in the top row and two baselines below. Clip source is held-out OpenDV clips. Videos of all rollouts are included in the supplementary archive.

\clearpage

% ---------- page 1 ----------

% ---------- page 2 ----------

% ---------- page 3 ----------
